\documentclass[onefignum,onetabnum]{siamonline250211}

\usepackage{lipsum}
\usepackage{amsfonts}
\usepackage{graphicx}
\usepackage{epstopdf}
\usepackage{algorithmic}
\ifpdf
  \DeclareGraphicsExtensions{.eps,.pdf,.png,.jpg}
\else
  \DeclareGraphicsExtensions{.eps}
\fi

\usepackage{enumitem}
\setlist[enumerate]{leftmargin=.5in}
\setlist[itemize]{leftmargin=.5in}

\usepackage{chngcntr}
\counterwithout{theorem}{section}

\newsiamremark{remark}{Remark}
\newsiamremark{hypothesis}{Hypothesis}
\crefname{hypothesis}{Hypothesis}{Hypotheses}
\newsiamthm{claim}{Claim}
\newsiamremark{fact}{Fact}
\crefname{fact}{Fact}{Facts}

\DeclareMathOperator*{\argmax}{arg\,max}

\usepackage{makecell}
\usepackage{amssymb}
\usepackage{multirow}

\usepackage{longtable,booktabs,array}
\usepackage{calc} 

\headers{Inferring the Winner among  Dependent Binomials}{A. Painsky}

\title{Inferring the Winner among  Dependent Binomials}

\author{Amichai Painsky\thanks{School of Industrial Engineering and Department of Statistics and Operations Research, Tel Aviv University, Israel
  (\email{amichaip@tauex.tau.ac.il}, \url{https://amichai.sites.tau.ac.il/}).}
}

\usepackage{amsopn}

\ifpdf
\hypersetup{
  pdftitle={Inferring the Winner among Dependent Binomials},
  pdfauthor={Amichai Painsky}
}
\fi

\begin{document}
\setcounter{theorem}{0}
\maketitle

\begin{abstract}
Modern comparative studies typically evaluate large collections of competing models, algorithms, or decision procedures on a common dataset. In many applications, the resulting performances are represented as dependent binomial variables, where each procedure accumulates successes and failures over shared observations. In such settings, the main inferential problem is not merely identifying the empirically best-performing procedure, but rather constructing statistically valid confidence sets guaranteed to contain a truly optimal competitor. In this work, we develop a new framework for winner inference among dependent binomial variables based on pairwise variance and pairwise complexity adaptation. For finite candidate classes, we derive pairwise empirical Bernstein confidence sets whose radii  directly  depend on empirical pairwise variances and disagreement probabilities between competing procedures. We then extend this perspective through a new pairwise Rademacher complexity framework for the induced comparison class. Unlike classical approaches, the resulting Rademacher-based confidence sets do not explicitly depend 
on the number of competitors and naturally extend to continuously parameterized or effectively infinite candidate classes. In addition, We derive refined finite-sample variants together with a matching worst-case lower bound, establishing rate-optimal scaling for the class of threshold confidence sets considered in this work. Extensive experiments on synthetic and real-world datasets demonstrate substantial improvements over classical alternatives while maintaining explicit finite-sample, distribution-free guarantees.
\end{abstract}



\section{Introduction}\label{intro}
Modern statistical and machine-learning practice typically involves comparing very large collections of competing procedures, models, algorithms, or decision rules on a common dataset. Popular examples include hyperparameter tuning, feature-selection pipelines, ensemble learning, recommendation systems, medical screening procedures and large-scale benchmark studies comparing hundreds or thousands of predictive models. In such settings, the practitioner often wishes to answer a fundamentally inferential question: \emph{which procedures can still plausibly be considered optimal after observing the data?} Equivalently, after selecting the empirically best-performing procedure, one seeks a statistically valid confidence set guaranteed to contain a truly optimal competitor with prescribed confidence. Despite the apparent simplicity of this problem, it becomes highly nontrivial in modern comparative studies, as all the procedures are evaluated on the same observations, inducing strong and highly structured dependence between empirical performances. Consequently, the effective statistical difficulty is governed not merely by the number of candidate procedures, but by their interdependence. Understanding how to exploit this structure while retaining  finite-sample guarantees is the central problem studied in this work.

Our problem is closely related to several classical and modern research directions. Classical ranking-and-selection and subset-selection procedures study confidence guarantees for identifying the best population among finitely many competitors, primarily under independent Gaussian or multinomial models. More recent work on best-arm identification in stochastic bandits develops adaptive sequential procedures for identifying the optimal arm with minimal sample complexity. At the same time, modern post-selection and selective-inference frameworks study inference after choosing the empirical winner, particularly in high-dimensional regression and Gaussian mean-vector models. Nevertheless, substantial gaps remain between these literatures and modern comparative study settings. Existing ranking-and-selection methods typically assume independent populations or finite multinomial structures. Sequential bandit methods focus on adaptive sampling rather than post-selection inference.  Modern selective-inference procedures frequently rely on asymptotic approximations, Gaussian limit theory, or bootstrap calibration schemes that do not provide explicit finite-sample guarantees under dependent binomial observations. Most importantly, existing methods rarely exploit the localized dependence geometry naturally induced by simultaneously evaluated procedures.

In this work, we develop a new framework for winner inference under dependent binomial observations based on pairwise variance and pairwise complexity adaptation. We first observe that the inferential target, the gap between the empirical winner and the true winner, is inherently pairwise rather than coordinate-wise. This viewpoint leads to two complementary methodological developments. In the finite-cardinality regime, we derive new pairwise empirical Bernstein (PEB) confidence sets that adapt directly to pairwise disagreement probabilities and empirical pairwise variances. These procedures substantially sharpen classical coordinate-wise concentration methods whenever competing procedures are highly redundant or strongly positively dependent. Then, we extend the pairwise perspective beyond finite collections through a new Rademacher complexity framework that controls winner-relative fluctuations via the complexity of the induced pairwise comparison class. Unlike classical union-bound-based approaches, the resulting confidence radii do not explicitly depend on the ambient cardinality and naturally extend to continuously parameterized or effectively infinite procedure classes. We further refine these bounds using concentration inequalities of Bartlett, Bousquet and Mendelson 
\cite{bartlett2002localized}, yielding practically improved finite-sample constants while preserving complexity adaptivity.

Our results establish that the proposed procedures recover the classical worst-case rates for finite candidate classes while potentially achieving dramatically sharper confidence sets in structured dependent regimes. Moreover, for threshold confidence sets, this rate is unavoidable up to universal constants in typical regimes, as formally defined below. We complement the theoretical analysis with extensive experiments on both synthetic and real-world datasets. The experiments include highly dependent synthetic nested-error models, large-scale lasso regularization paths on IMDb sentiment classification, exhaustive combinatorial model selection on the Adult Income dataset, and massive combinatorial preference inference on MovieLens involving more than half a million candidate procedures. Across the experiments, PEB consistently produces substantially sharper
confidence sets, while the Rademacher procedure provides a
cardinality-free alternative whose empirical performance reflects the
effective complexity of the pairwise comparison class. Taken together, our results demonstrate that pairwise geometry often governs the effective statistical complexity in comparative studies.

\section{Definitions and Problem Statement}
\label{defs}
Let $\mathcal{X}$ be a collection of $|\mathcal{X}|=A$ possibly dependent Bernoulli variables. For simplicity, we first assume that $A$ is finite and known. Later, we drop this assumption in Section \ref{sec:Rademacher}. Let $X=X(1),...,X(A) \in \{0,1\}^A$ be a vector representation of the $A$ variables in  $\mathcal{X}$. Let $p=p_1,...,p_A \in [0,1]^A$ be the corresponding vector of Bernoulli parameters, such that $p_u\triangleq\mathbb{P}(X(u)=1)$ for $u=1,...,A$. 
 Denote the sorted values of $p$ as $p_{(\cdot)}=p_{(1)}\geq p_{(2)}\geq ... \geq p_{(A)}$. Let $s\in\argmax_{u\in\mathcal{X}}p_u$ be any fixed
population maximizer, so that $p_s=p_{(1)}$.
When several population maximizers exist, the choice of $s$
is made independently of the observed sample.
 

Let $X^n \in \{0,1\}^{A\times n}$ be a sample of $n$ independent vector observations from $X$. Denote $X^n(u)=X_1(u),...,X_n(u)\in\{0,1\}^n$ as the marginal sample of the variable $u$, for  $u=1,...,A$. 
Let $N_u=\sum_{i=1}^n X_i(u)$ be its  corresponding number of successes. That is, $N_u \sim \text{Bin}(n,p_u)$. Let $\hat{p}_u=N_u/n$ be the maximum likelihood estimator of $p_u$. Let $t\in\argmax_{u\in\mathcal{X}}\hat p_u$ be an empirical
maximizer, selected using a fixed measurable tie-breaking rule,
and write $\hat p_t=\hat p_{(1)}$.
Neither the population maximizer nor the empirical maximizer
is assumed to be unique. Throughout, $s$ denotes a fixed population maximizer, whereas
$t=t(X^n)$ denotes the data-dependent empirical maximizer. The coverage guarantees below hold
for every fixed choice of the population maximizer $s$.


In this work we seek a subset of $\mathcal{X}$ that contains $s$ with high confidence. That is, given  $\mathcal{X}$ and a prescribed confidence level $1-\delta$, we seek a   \textit{confidence set} $\mathcal{I}(X^n) \subseteq \mathcal{X}$ such that 
\begin{align}\label{obj}
   \mathbb{P}( s\in \mathcal{I}(X^n))\geq 1-\delta. 
\end{align}
Naturally, we seek a minimal size $\mathcal{I}(X^n)$, such that  $\mathbb{E}|\mathcal{I}(X^n)|$ is as small as possible. We require~\eqref{obj} to hold for every sample size $n$.
The proposed procedures provide this guarantee with explicit
thresholds, allowing arbitrary dependence among coordinates
within each observation vector.

We focus on Bernoulli observations to capture comparative studies with
binary outcomes. Yet, our proposed confidence-sets require only bounded observations
and extend to coordinates in $[0,1]$, with unchanged thresholds and
constants. We state this extension explicitly at the end of
Section~\ref{sec:Rademacher}.

\section{Previous Work}
\label{Previous_Work}

The problem of identifying the best-performing population, model, or algorithm has a long history in statistics, machine learning, and sequential decision theory. Existing works span several related directions, including classical ranking-and-selection, subset selection for multinomial populations, best-arm identification in stochastic bandits, post-selection and rank inference, and model confidence sets. Our work is closely related to all of these lines of research, while differing from each in several fundamental ways.

The classical ranking-and-selection (R\&S) literature studies procedures for identifying the best population among finitely many competitors under uncertainty. Early works include Bechhofer \cite{Bechhofer1954}, Gupta \cite{Gupta1965}, and Dudewicz \cite{dudewicz1970confidence}, with broader developments summarized in \cite{GibbonsEtAl1999,GuptaPanchapakesan2002,balakrishnan2007advances}. These works primarily consider Gaussian populations and develop selection procedures,
confidence sets, and indifference-zone guarantees for identifying the population with the
largest or smallest mean. Closely related are subset-selection procedures for multinomial distributions. Gupta and Nagel  \cite{gupta1967selection} introduced exact subset-selection procedures for multinomial populations and characterized minimax-optimal guarantees for selecting a minimal subset containing the most probable category. Berger \cite{berger1980minimax} established corresponding minimax optimality results, while subsequent extensions appear in \cite{GuptaLiang1989,NgPanchapakesan2007,Bakir2013}.
More recently, Painsky \cite{painsky2025near} revisited this problem from the perspective of machine-learning comparative studies and proposed near-optimal subset-selection procedures for multinomial winner inference. Our framework may be viewed as a generalization of this setting. In the multinomial model, each observation contributes exactly one winner and the dependence structure is entirely determined by the simplex constraint. In contrast, our setting observes a Bernoulli vector on every sample, allowing arbitrary dependence between competing procedures.

Another major line of work studies best-arm identification (BAI) in stochastic multi-armed bandits. Foundational contributions include \cite{EvenDarEtAl2002,MannorTsitsiklis2004,AudibertBubeck2010}, followed by substantial developments in \cite{KarninEtAl2013,GarivierKaufmann2016}. These works primarily focus on adaptive sequential sampling procedures that identify the best arm with prescribed confidence while minimizing sample complexity. Classical BAI methods assume that sampling one arm reveals only that arm's reward and that arms are statistically independent. This differs fundamentally from our setting, where every sample simultaneously reveals the outcomes of all competing candidates. Consequently, our work focuses on post-selection inference after simultaneous evaluation rather than adaptive allocation or stopping-time optimization. Variance-adaptive extensions have also been studied. For example, Lu, Tao, and Zhang \cite{LuTaoZhang2021} proposed variance-dependent BAI procedures whose complexity adapts to marginal arm variances. More recently, Saad, Blanchard, and Verzelen \cite{SaadBlanchardVerzelen2023} studied covariance-adaptive best-arm identification under simultaneous observations and correlated arms. Their work is among the closest existing frameworks to ours, as they show that covariance adaptation can substantially improve elimination complexity in correlated settings. However, their focus remains sequential identification, whereas our framework studies post-selection confidence inference.

Another closely related direction studies rank verification and
post-selection inference. Hung and Fithian~\cite{HungFithian2019}
introduced exact procedures for rank verification in exponential-family
models, with additional developments appearing in
\cite{MayminGutmann1992,FinnerStrassburger2002,Sood2025}.
Zhang, Lee, and Lei~\cite{ZhangLeeLei2024} developed confidence sets
for the population-optimal coordinate using cross-validation and
exponential weighting. Their procedure provides asymptotic marginal
coverage under their assumptions, accommodates population ties, and
allows high-dimensional candidate collections.
More recently, Kim and Ramdas~\cite{KimRamdas2025} developed
dimension-agnostic confidence sets for the best coordinate under
potentially strong dependence. These works address inferential objectives closely related to ours,
and their scope extends beyond Gaussian observations and
fixed-dimensional settings. Our contribution emphasizes explicit
finite-sample guarantees for simultaneously observed bounded
coordinates, with thresholds that adapt to empirical pairwise
variances or pairwise Rademacher complexity.
In particular, the Rademacher formulation in
Section~\ref{sec:Rademacher} accommodates potentially infinite
candidate classes through complexity control.


The model confidence set (MCS) framework of
Hansen et al.~\cite{HansenEtAl2011} constructs confidence sets
for the set of population-optimal models under general loss
functions. When the optimum is non-unique, MCS targets
simultaneous inclusion of all optimal models, a stronger
requirement than~\eqref{obj}, which guarantees coverage of
each fixed population maximizer individually.
This stronger target can lead to larger confidence sets.
MCS relies on bootstrap-based elimination and provides
asymptotic coverage under its assumptions.
Recent extensions include sequential and time-uniform
variants~\cite{ArnoldEtAl2024}.


\section{Main Results}
\label{main_results}
Our goal is to construct a confidence set $\mathcal{I}(X^n)$ with a minimal expected size such that $s\in \mathcal{I}(X^n) $ with high confidence. Our point of departure is the coordinate-wise benchmark scheme described below. 

\subsection{The Coordinate-wise Benchmark}\label{benchmark section}

A natural choice for the desired objective is to define $\mathcal{I}(X^n)$ as the collection of variables with the largest number of successful draws in the sample, as proposed in   \cite{gupta1967selection,berger1980minimax,painsky2025near}. Specifically, define 
\begin{align}\label{CI}
\mathcal{I}(X^n)=\{u\;|\;\hat{p}_u\geq \hat{p}_{(1)}-D(X^n)\}.
\end{align} 
For example, $D(X^n)=0$ corresponds to retaining only the empirical
winner, while $D(X^n)\geq\hat p_{(1)}$ corresponds to retaining all
candidates. Our primary objective is to construct confidence sets with
small expected cardinality. Within  
threshold confidence sets (\ref{CI}), the radius $D(X^n)$ provides a
natural measure of inferential resolution. Thus, we seek a small data-dependent radius $D(X^n)$ satisfying
\begin{align}\label{CI2}
   \mathbb{P}( \hat{p}_{(1)}-\hat{p}_{s} \leq D(X^n))\geq 1-\delta.
\end{align}

Painsky \cite{painsky2025near} studied (\ref{CI2}) in a multinomial setting where $N_1,...,N_A\sim\text{Mult}(n,p)$. We follow similar derivation steps to attain a basic benchmark for our study. First, observe 
\[
  \hat{p}_{(1)}-\hat{p}_{s}=(\hat{p}_{(1)}-p_{t})+(p_{t}-p_{s})+(p_{s}-\hat{p}_{s})\leq (\hat{p}_{(1)}-p_{t})+(p_{s}-\hat{p}_{s}) \leq 2\sup_{u\in\mathcal{X}}|p_u-\hat{p}_u| 
\]
where the first inequality is due to $p_{t}-p_{s}\leq 0$, following the definition of $s$. Therefore, it is enough to consider the worst-case parameter, $\sup_{u\in \mathcal{X}}|p_u-\hat{p}_u|$ to control the desired objective. Specifically, we seek minimal expected length $T(X^n)$ such that \(\sup_{u\in\mathcal{X}}|p_u-\hat{p}_u|\leq T(X^n) \) with high confidence.  Painsky \cite{painsky2025near} derived $T(X^n)$ under a multinomial setting. The obtained data-dependent $T(X^n)$ was shown to be near-optimal, and its worst-case performance is of order $O(\sqrt{\log(1/\delta)/n})$, independent of the number of variables $A$. Intuitively, the multinomial constraint $\sum_{u=1}^A p_u=1$
limits the total marginal variance,
$\sum_{u=1}^A p_u(1-p_u)\leq1$, allowing uniform estimation
error to be controlled independently of $A$. See \cite{kontorovich2024distribution} for further details.  Unfortunately, we cannot expect a similar result under the dependent binomial model, as discussed below (see Theorem  \ref{thm:worst-case-lower}). For example, \cite{CohenK23} showed that the worst-case performance of  $\sup_{u\in \mathcal{X}}|p_u-\hat{p}_u|$ is $\Omega(\sqrt{\log(A)/n})$ in this setting. Hence, we derive a basic benchmark scheme by applying coordinate-wise binomial confidence intervals (CIs) for each variable, followed by a union bound. Specifically, by considering the empirical Bernstein (EB)  bound for each coordinate (following Theorem $4$ of \cite{maurer2009empirical}, for example) we attain  
\begin{align}
    |p_u-\hat{p}_u|\leq \sqrt{
\frac{2\hat p_u (1-\hat p_u)\log(4/\delta)}{n-1}
}
+
\frac{7\log(4/\delta)}{3(n-1)}
\end{align}
with probability $1-\delta$. Then, we utilize a union bound for all $u=1,...,A$ simultaneously, and conclude that \begin{align}\label{EB}
T^{\text{EB}}(X^n)=\sqrt{
\frac{2 \max_{u\in\mathcal{X}}\hat p_u (1-\hat p_u)\log(4A/\delta)}{n-1}
}
+
\frac{7\log(4A/\delta)}{3(n-1)}
\end{align} 
where $D^{\text{EB}}(X^n)=2T^{\text{EB}}(X^n)$.
The resulting confidence radius is of order
$O(\sqrt{\log(A/\delta)/n})$, as expected. Yet, it is data-dependent and may be significantly smaller in cases where all $\hat{p}_u$ are far from $1/2$. Notice that a simpler yet typically weaker result may be obtained by applying Hoeffding's inequality. Specifically, by applying Theorem $1$ of \cite{maurer2009empirical} to every variable $u=1,...,A$, followed by a union bound, we obtain $T^{\text{Hoeff}}(X^n)=\sqrt{\log(2A/\delta)/(2n)}$. This improves the constant terms in (\ref{EB}), but the resulting
bound does not adapt to the observed empirical variances. We emphasize that both results are restricted to a finite and known alphabet size. Hence, they do not apply to a case where an infinite number of possibly dependent variables are considered. More importantly, the schemes above 
only consider the marginal observations of each variable. That is, by constructing coordinate-wise CIs, the obtained scheme is oblivious to the correlations between the variables, and may be overly conservative. For example, assume that all $A$ variables are identical so that $\hat{p}_u=\hat{p}_v$ for every $u,v \in \mathcal{X}$. Then, $\hat{p}_{(1)}=\hat{p}_s$ while both $T^{\text{EB}}(X^n)$ and $T^{\text{Hoeff}}(X^n)$ demonstrate the same $O(\sqrt{\log(A/\delta)/n})$ behavior, as in the general case. This emphasizes the need for a confidence radius $D(X^n)$ that is sensitive to the dependence among the variables.

\subsection{The Pairwise Empirical Bernstein Scheme} \label{sec:PEB}

We now introduce our first main result. Theorem \ref{thm:pairwise-eb} below introduces the \textit{pairwise empirical Bernstein} (PEB) scheme, a new confidence set that accounts for the pairwise dependence among the collection of variables. As opposed to benchmarks above, it depends on both the marginal means and the empirical covariances between the variables. 

\begin{theorem}[\textbf{Pairwise Empirical Bernstein Confidence Set}]
\label{thm:pairwise-eb}
Fix any integer $n\geq 2$ and a confidence parameter
$\delta\in(0,1)$. For every  \(u,v\in\mathcal{X}\), define the empirical pairwise variance
\begin{align}\label{pairwise_variance}
\hat V_{u,v}(X^n)
=
\frac1{n-1}
\sum_{i=1}^n
\left(
X_i(u)-X_i(v)
-(\hat p_u-\hat p_v)
\right)^2.
\end{align}
Define 
\[
T^{PEB}_u(X^n)=
\sqrt{
\frac{
2\hat V_{t,u}(X^n)\log(2A/\delta)
}{
n
}
}
+
\frac{
14\log(2A/\delta)
}{
3(n-1)
}
\]
and let
\[
\mathcal{I}^{\text{PEB}}(X^n)
\triangleq
\left\{
u\;\bigg|\;
\hat p_u
\ge \hat{p}_{(1)}-T^{PEB}_u(X^n)
\right\}.
\]
Then, the following finite-sample coverage guarantee holds,
\[
\mathbb{P}(s\in \mathcal{I}^{\text{PEB}}(X^n))
\ge
1-\delta.
\]

\end{theorem}
The proof of this theorem is provided in Section SM$1$ of the supplementary material. In the proof, we fix a population maximizer
$s\in\argmax_{u\in\mathcal X}p_u$ 
and define the pairwise differences
$Y_i(v)=X_i(v)-X_i(s)$, suppressing their dependence on
the fixed reference $s$ in the notation.
Applying an EB inequality to these variables yields
high-probability bounds on the empirical gaps in terms of
the corresponding empirical pairwise variances
$\hat V_{v,s}(X^n)$. A union bound then ensures that these inequalities hold simultaneously for all \(v\in\mathcal X\). Letting \(t\) denote the empirical maximizer, the condition \(p_s\ge p_t\) implies that the empirical gap \(\hat p_t-\hat p_s\) is controlled entirely by its deviation term, and therefore satisfies the defining inequality of the confidence set. Consequently, \(s\in\mathcal I^{\mathrm{PEB}}(X^n)\) with probability at least \(1-\delta\).

Theorem~\ref{thm:pairwise-eb} controls the winner-relative fluctuations
through pairwise empirical variances
$\hat V_{t,u}(X^n)$. For any fixed pair of candidates $u,v\in\mathcal X$,
the Bernoulli structure gives
\[
\operatorname{Var}(X(u)-X(v))
=
d_{u,v}-(p_u-p_v)^2,
\]
where
$d_{u,v}=\mathbb P(X(u)\neq X(v))$
is the pairwise disagreement probability. Consequently, the pairwise variance can be small even when both
marginal variances are large, explaining the advantage of PEB when
candidates frequently agree. This interpretation is specific to binary
observations.  The obtained covariance adaptive is closely related to the elimination complexities studied by Saad, Blanchard, and Verzelen
\cite{SaadBlanchardVerzelen2023}, although our setting and inferential
objective are fundamentally different. 

Let us compare the PEB with the coordinate-wise EB scheme (\ref{EB}). Let
\[
\widehat V_u(X^n)
=
\frac{1}{n-1}
\sum_{i=1}^n
\bigl(X_i(u)-\hat p_u\bigr)^2
=
\frac{n}{n-1}\hat p_u(1-\hat p_u).
\]
Using $(a-b)^2\leq 2a^2+2b^2$, we obtain
\[
\widehat V_{t,u}(X^n)
\leq
2\widehat V_t(X^n)+2\widehat V_u(X^n)
\leq
\frac{4n}{n-1}
\max_{v\in\mathcal X}\hat p_v(1-\hat p_v).
\]
It follows that
\(
T_u^{\mathrm{PEB}}(X^n)
\leq
D^{\mathrm{EB}}(X^n)
\)
and therefore
\[
I^{\mathrm{PEB}}(X^n)
\subseteq
I^{\mathrm{EB}}(X^n)
\]
for every observed sample. Notice that $T_u^{\mathrm{PEB}}$ is directly
the threshold used in the PEB confidence set, whereas
$D^{\mathrm{EB}}=2T^{\mathrm{EB}}$ is the threshold used in the
coordinate-wise confidence set. An even sharper comparison is available when
\(
\widehat{\operatorname{Cov}}\bigl(X(t),X(u)\bigr)\geq0.
\)
In this case,
\[
\widehat V_{t,u}(X^n)
\leq
\widehat V_t(X^n)+\widehat V_u(X^n)
\leq
\frac{2n}{n-1}
\max_{v\in\mathcal X}\hat p_v(1-\hat p_v),
\]
so that the leading square-root term of the PEB threshold improves by
approximately a factor of $1/\sqrt{2}$ relative to the coordinate-wise
threshold. The improvement may be substantially greater under strong
positive dependence, since the pairwise variance directly accounts for
the empirical covariance between the candidates. For example, if $X_i(u)=X_i(v)$ for all $i$, then
$\widehat V_{u,v}(X^n)=0$, so the corresponding PEB threshold reduces
to its lower-order remainder term. However, if all
candidates are identical, all empirical gaps are zero and the confidence set contains every candidate. It is important to emphasize that PEB allows a more flexible confidence set, as $T^{\text{PEB}}_u(X^n)$ is not uniform for all the variables and  depends on $u$.

Both the coordinate-wise and pairwise EB procedures fundamentally rely on finite cardinality union bounds and therefore require the number of candidate procedures \(A\) to be finite and known in advance. Extending winner inference beyond this finite setting requires a different complexity-based approach, which we develop in the following section.

\subsection{The Pairwise Rademacher Scheme} \label{sec:Rademacher}
The pairwise perspective developed above naturally extends beyond finite collections of variables. In modern comparative studies, the candidate family may be continuously parameterized or effectively infinite, while still exhibiting substantial redundancy and overlap. In such regimes, the relevant statistical difficulty is governed less by the nominal number of competitors and more by the effective complexity of the induced pairwise comparison class.
Motivated by this observation, we develop a complexity-based extension of the pairwise framework using Rademacher averages. For a possibly infinite candidate class, we define
\(
\hat p_{(1)}
=
\sup_{u\in\mathcal X}\hat p_u.
\)
We assume that the population supremum is attained by at least one
$s\in\mathcal X$ and that all suprema appearing below are measurable.

\begin{theorem}[\textbf{Pairwise Rademacher Confidence Set}]\label{Thm: Rademacher}
Fix any integer $n\geq 1$ and 
$\delta\in(0,1)$. Let \(\sigma_1,\dots,\sigma_n\) be  Rademacher variables, independent of  $X^n$. Define
\[
\widehat{\mathfrak R}_{\mathrm{pair}}
=
\mathbb E_\sigma
\left(
\sup_{u,v \in \mathcal{X}}
\frac1n\sum_{i=1}^n
\sigma_i\bigl(X_{i}(u)-X_i(v)\bigr)
\,\middle|\,
X^n
\right).
\]
Define 
\[
T^{\text{Rad}}(X^n)
=
2\widehat{\mathfrak R}_{\mathrm{pair}}
+
3\sqrt{\frac{2\log(2/\delta)}{n}},
\]
and let
\[
I^{\text{Rad}}(X^n)
=
\left\{
u\;|\;\hat p_u\ge \hat p_{(1)}-T^{\text{Rad}}(X^n)
\right\}.
\]
Then, the following finite-sample coverage guarantee holds,
\[
\mathbb P(s\in I^{\text{Rad}}(X^n))\ge 1-\delta.
\]
\end{theorem}
The proof of this theorem is provided in Section SM$2$ of the supplementary material. Its main conceptual ingredient is a Rademacher complexity argument adapted to the pairwise function $
\{x\mapsto x(u)-x(v):u,v\in\mathcal X\}.$ The proof first reduces the quantity \(\hat p_{(1)}-\hat p_s\) to the maximal pairwise deviation process,
\(
\sup_{u,v\in\mathcal X}
\bigl\{(\hat p_u-\hat p_v)-(p_u-p_v)\bigr\}.
\)
A standard symmetrization argument is then applied, after which independent Rademacher variables are used to symmetrize the process and express its expectation in terms of the empirical pairwise Rademacher complexity \(\widehat{\mathfrak R}_{\mathrm{pair}}\). Finally, McDiarmid's inequality is applied both to the deviation process and to \(\widehat{\mathfrak R}_{\mathrm{pair}}\), yielding the desired high-probability bound.

Theorem \ref{Thm: Rademacher} extends the pairwise viewpoint developed earlier beyond finite collections of variables by replacing explicit cardinality dependence with a complexity measure of the induced pairwise comparison class, \(
\mathcal F_{\mathrm{pair}}
=
\{X(u)-X(v):u,v\in\mathcal X\}
\). Unlike union-bound-based approaches whose confidence radii scale explicitly with \(\log A\), the Rademacher formulation depends only on the empirical complexity of the family $\mathcal{F}_{pair}$ and therefore remains meaningful even when the number of variables is effectively infinite. To our knowledge, currently known winner inference procedures for dependent binomial models do not provide complexity-controlled guarantees independent of the ambient cardinality. 
More broadly, Theorem \ref{Thm: Rademacher} connects winner inference with empirical-process theory and suggests that the effective inferential complexity is governed by pairwise comparison structure rather than ambient cardinality.

When competing procedures behave similarly on many observations, pairwise disagreements become sparse and the induced comparison class exhibits substantially smaller oscillations than coordinate-wise fluctuations. Consequently, the Rademacher complexity may remain small even when the number of variables is extremely large. For example, consider once again the case where $X_i(u)=X_i(v)$ for all $i=1,...,n$. This leads to $\widehat{\mathfrak R}_{\mathrm{pair}}=0$, as desired. 
On the other hand, for finite candidate classes, the pairwise Rademacher complexity admits
the generic upper bound of order $\sqrt{\log A/n}$ given below.


\begin{proposition}[\textbf{Finite-class upper bound}] \label{prop: rademacher worst case}
For every  $X^n \in \{0,1\}^{A\times n}$, we have
\(
\widehat{\mathfrak R}_{\mathrm{pair}}
\le
2\sqrt{{2\log(2A)}/{n}}.
\)
Consequently,
\(
\widehat{\mathfrak R}_{\mathrm{pair}}
=
O\!\left(\sqrt{{\log A}/{n}}\right).
\)
\end{proposition}
The proof of this proposition is provided in Section SM$3$ of the supplementary material. The argument relates the pairwise Rademacher complexity to a standard finite-class Rademacher process and then applies Massart's finite-class lemma \cite{massart2000some}. 

In practice, we compute \(\widehat{\mathfrak R}_{\mathrm{pair}}\) by drawing \(B\) independent Rademacher vectors $\sigma^{(b)}=\sigma^{(b)}_1,\dots,\sigma^{(b)}_n$ for 
$b=1,\dots,B.$ For each \(b\), we compute $S_u^{(b)}
=
\frac1n\sum_{i=1}^n \sigma_i^{(b)}X_i(u)$ for $ u=1,\dots,A.$
Then we estimate 
\[
\widehat{\mathfrak R}_{\mathrm{pair,B}}
\triangleq
\frac1B\sum_{b=1}^B
\left(
\max_{u\in  \mathcal{X}}S_u^{(b)}
-
\min_{u\in \mathcal{X}}S_u^{(b)}
\right)\approx\widehat{\mathfrak R}_{\mathrm{pair}}. 
\]
This Monte Carlo approximation can be incorporated into the
finite-sample coverage guarantee. Fix a data-independent
$\eta\in(0,\delta)$ and let
\[
\varepsilon_{n,B}(\eta)
=
\sqrt{\frac{2\log(1/\eta)}{nB}},
\qquad
\overline{\mathfrak R}_{\mathrm{pair,B}}
=
\widehat{\mathfrak R}_{\mathrm{pair,B}}
+\varepsilon_{n,B}(\eta).
\]
Then, conditional on the observations we have
\begin{equation}\label{eq:rad-mc-upper}
\mathbb{P}_{\sigma}\!\left(
\widehat{\mathfrak R}_{\mathrm{pair}}
>
\overline{\mathfrak R}_{\mathrm{pair,B}}
\,\middle|\,X^n
\right)
\le \eta.
\end{equation}
Indeed, the estimator is a function of $nB$ independent Rademacher
signs, and changing one sign changes its value by at most $2/(nB)$.
The bound therefore follows from McDiarmid's inequality. A detailed proof of \eqref{eq:rad-mc-upper} and the resulting
coverage guarantees is provided at the end of Section~SM4
of the supplementary material.

Consequently, an implementable version of
Theorem~\ref{Thm: Rademacher} uses the radius
\[
T^{\mathrm{Rad}}_B(X^n)
=
2\overline{\mathfrak R}_{\mathrm{pair,B}}
+
3\sqrt{\frac{2\log(2/(\delta-\eta))}{n}}.
\]
The resulting confidence set has coverage at least $1-\delta$,
where probability is taken jointly over the observations and the
Monte Carlo signs. This follows by applying
Theorem~\ref{Thm: Rademacher} with failure probability
$\delta-\eta$ and combining its event with
\eqref{eq:rad-mc-upper}. The same construction applies to the refined procedure in Theorem~\ref{thm: refined Rademacher} below. 
In practice, $\eta$ can be chosen to consume only a small fraction
of the total error budget, since the Monte Carlo correction depends
only logarithmically on $1/\eta$ and decreases as $B^{-1/2}$.
The number of Monte Carlo draws $B$ is chosen by the practitioner
and can be increased to reduce this correction, subject to
computational resources. In our experiments, we use $B=10000$
and $\eta=0.01\delta$.


While Theorem~\ref{Thm: Rademacher} yields favorable complexity-dependent rates and naturally extends beyond finite candidate classes, its finite-sample constants may become conservative in practice. In particular, the lower-order concentration term, $3\sqrt{{2\log(2/(\delta-\eta))}/{n}}$ may dominate the bound even when the empirical pairwise complexity itself is relatively small. Motivated by this observation, we next introduce a refined variant based on the localized Rademacher complexity result \cite{bartlett2002localized}, leading to substantially improved finite-sample constants.

\begin{theorem}[\textbf{Refined Pairwise Rademacher Confidence Set}]\label{thm: refined Rademacher}
Fix any integer $n\geq 1$ and 
$\delta\in(0,1)$.
Choose data-independent $\delta_1,\delta_2>0$ satisfying
$\delta_1+\delta_2=\delta$. Define 
$$T^{\text{RR}}(X^n)=2
\left(
\sqrt{
\widehat{\mathfrak R}_{\mathrm{pair}}
+\frac{\log(1/\delta_2)}{2n}
}
+
\sqrt{\frac{\log(1/\delta_2)}{2n}}
\right)^2
+
\sqrt{\frac{2\log(1/\delta_1)}{n}}
$$
and let 
\[
\mathcal{I}^{\text{RR}}(X^n)
=
\left\{
u\;|\;\hat p_u\ge \hat p_{(1)}-T^{\text{RR}}(X^n)
\right\}.
\]
Then, the following finite-sample coverage guarantee holds,
\[
\mathbb P(s\in \mathcal{I}^{\text{RR}}(X^n))\ge 1-\delta.
\]
\end{theorem}
The proof of this theorem is provided in Section SM$4$ of the supplementary material. The argument applies the localized Rademacher complexity result of Bartlett, Bousquet, and Mendelson  \cite{bartlett2002localized} to the pairwise function class $\mathcal F_{\mathrm{pair}}$ defined above. As in Theorem~\ref{Thm: Rademacher}, the quantity \(\hat p_{(1)}-\hat p_s\) is reduced to a maximal pairwise deviation process controlled by the expected empirical pairwise Rademacher complexity. Then, the Bartlett--Bousquet--Mendelson inequality is used to replace this expectation by the observed empirical complexity \(\widehat{\mathfrak R}_{\mathrm{pair}}\), yielding a fully data-dependent high-probability bound.

The refined bound preserves the same complexity-adaptive structure as the original formulation while substantially improving the lower-order finite-sample constants. In particular, the refinement replaces the additive concentration overhead appearing in Theorem~\ref{Thm: Rademacher} by a significantly smaller correction term, while only mildly inflating the data-dependent complexity component itself. This tradeoff leads to substantially sharper confidence radii in many structured dependent regimes, where \(\widehat{\mathfrak R}_{\mathrm{pair}}\) is already very small due to strong redundancy and sparse pairwise disagreements.

\medskip
\noindent\textbf{Remark (Extension to bounded observations):}
Suppose that the observation vectors are i.i.d., with
$X_i(u)\in[0,1]$ for every candidate $u$, allowing arbitrary dependence
among coordinates. Define
$p_u=\mathbb{E}(X_i(u))$ and
$\hat p_u=n^{-1}\sum_{i=1}^n X_i(u)$.
With the same definitions of the empirical pairwise variance and
pairwise Rademacher complexity,
Theorems~\ref{thm:pairwise-eb}, \ref{Thm: Rademacher},
and~\ref{thm: refined Rademacher} hold with unchanged thresholds
and constants, under their respective assumptions.
The finite-class bound in
Proposition~\ref{prop: rademacher worst case} also remains valid.
Furthermore, the worst-case lower bound in
Theorem~\ref{thm:worst-case-lower} applies to this broader model,
since its Bernoulli construction belongs to the class of bounded
observations.

\section{Lower Bounds}\label{section_LB}

The bounds developed above naturally raise the question of whether their dependence on the number of candidates and the sample size can be
substantially improved in general. While the pairwise EB and Rademacher
formulations may yield significantly sharper confidence sets in favorable dependent regimes, their worst-case behavior should ultimately be compared against the intrinsic statistical difficulty of the problem. To this end, we present a worst-case lower bound showing that, in the absence of additional structural assumptions, the
$\sqrt{\log A/n}$ scaling is unavoidable up to universal constants in the non-saturated regime $\log A\lesssim n$. Thus, the $\sqrt{\log A/n}$ dependence on $A$ and $n$ is rate-optimal
within the class of uniformly thresholded confidence sets of the
form~\eqref{CI}. Theorem~\ref{thm:worst-case-lower} below summarizes the result.

\begin{theorem}[Worst-case lower bound]\label{thm:worst-case-lower}
Assume that
\(
n\geq 7\) and 
\(
3\leq A\leq \exp(c_0n),
\)
where $c_0\leq 1/3$ is a sufficiently small universal constant. Consider mutually independent variables \(X_i(s)\sim\operatorname{Ber}\left(1/2+\epsilon\right)\) and
\(
X_i(u)\sim\operatorname{Ber}\left(1/2\right)\)
for every $u\neq s$,
where
\(
\epsilon=a\sqrt{{\log(A-1)}/{n}}
\)
and $a>0$ is a sufficiently small universal constant. Then, there exist universal constants
$c,c_1,c_2>0$ such that
\[
c\sqrt{\frac{\log A}{n}}
\leq
\mathbb E(\hat p_t-\hat p_s)
\leq
\sqrt{\frac{\log A}{2n}},
\]
and
\[
\mathbb P\left(
\hat p_t-\hat p_s
\geq
c_1\sqrt{\frac{\log A}{n}}
\right)
\geq c_2.
\]
Consequently, if $D(X^n)$ defines the confidence set (\ref{CI}) and satisfies (\ref{CI2}) for some $\delta<c_2$, then
\[
\mathbb E(D(X^n))
\geq
c_1(c_2-\delta)
\sqrt{\frac{\log A}{n}}.
\]
In particular, if \(r_{A,n}\) is any deterministic sequence satisfying
\(
\mathbb{P}(\hat p_t-\hat p_s\le r_{A,n})\to1,
\)
then necessarily
\[
r_{A,n}
=
\Omega\!\left(
\sqrt{\frac{\log A}{n}}
\right).
\]
\end{theorem}

The proof of this theorem is provided in Section SM$5$ of the supplementary
material. The argument studies the empirical processes
$Z(u)=\hat p_u-\tfrac12$. For $u\neq s$, these variables are centered,
whereas $\mathbb E(Z(s))=\epsilon$, and
\(
\hat p_t-\hat p_s
=
\max_{u\in\mathcal X} Z(u)-Z(s).
\)
The upper bound is obtained by showing that the centered empirical
deviations are subgaussian with variance proxy of order $1/n$, and then
applying a standard maximal inequality for subgaussian processes. For
the lower bound, the proof rescales the $A-1$ variables corresponding
to $u\neq s$ into independent normalized Rademacher sums and applies a
lower bound on the expectation of the maximum of independent random
walks. Choosing
$\epsilon$ to be a sufficiently small constant multiple of
$\sqrt{\log(A-1)/n}$ leaves the resulting lower bound unchanged up to
a universal constant. A second-moment argument then converts the
expectation bound into a constant-probability lower bound, showing that
any high-probability deterministic upper bound $r_{A,n}$ must satisfy
the same scaling.

Theorem~\ref{thm:worst-case-lower} shows that the classical
$\sqrt{{\log A}/{n}}$ scaling is fundamentally unavoidable in the
worst case, in the non-saturated regime $\log A\lesssim n$. More
precisely, even in the simple setting of independent Bernoulli variables
with a unique population-optimal variable, whose mean exceeds those of
the remaining variables by only a sufficiently small multiple of
$\sqrt{\log(A-1)/n}$, the empirical winner exceeds the true winner by an
amount of order $\sqrt{{\log A}/{n}}$ with nonvanishing probability.
Consequently, any uniformly valid threshold confidence radius of the
form considered in~\eqref{CI} must exhibit this scaling
in the worst case.

This worst-case lower bound does not preclude substantially
sharper bounds in structured dependent settings.
Under the conditions of Theorem~\ref{thm:worst-case-lower},
it establishes the necessity of $\sqrt{\log A/n}$ scaling
for the expected radius of confidence sets defined by the
common threshold in~\eqref{CI}.
However, it does not provide a lower bound that depends on
pairwise variances or Rademacher complexity, and therefore
does not establish optimal adaptation to a given dependence
structure. Deriving such geometry-dependent or complexity-dependent
lower bounds remains an open challenge.
Thus, while the theorem establishes that the
$\sqrt{\log A/n}$ rate cannot generally be improved without
additional assumptions, the proposed methods may still achieve
significantly sharper bounds in strongly dependent regimes.


\section{Experiments}
\label{experiments}

We now evaluate the proposed procedures on both synthetic and real-world datasets. Our primary goal is to examine the extent to which pairwise variance and pairwise complexity adaptation improve winner inference in highly dependent comparative settings. The code is publicly available in the accompanying
GitHub repository\footnote{\url{https://github.com/AmichaiPainsky/InferringTheWinnerAmongDependentBinomials}}.

\subsection{Synthetic Experiments}
Our synthetic experiment is designed to isolate the central phenomenon motivating this work: large collections of highly dependent Bernoulli procedures whose effective statistical complexity is substantially smaller than their cardinality. We consider \(A=1000\) candidate procedures indexed over a one-dimensional grid $t_u \in [-1,1]$ for $u=1,\dots,A$. The corresponding Bernoulli success probabilities are  defined as 
\(p_u
=
0.55
+
0.2
\exp\!\left(
-{t_u^2}/{(2\sigma^2)}
\right)\)
with $\sigma=0.05$, followed by truncation to the interval
$p_u\in[0.05,0.95]$. Thus, the high mean procedures are concentrated near \(t_u=0\), while neighboring procedures possess very similar success probabilities. The observations are generated through a nested-error construction. For each sample \(i\), we draw $U_i\sim \mathrm{Uniform}(0,1)$ and define $X_i(u) = \mathbf1\{U_i\le p_u\}$.
Consequently, easier samples correspond to smaller values of \(U_i\), in which case many procedures simultaneously succeed, whereas difficult samples correspond to larger values of \(U_i\), in which case only the strongest procedures succeed. By construction,
$\mathbb{P}(X_i(u)=1)
=
\mathbb{P}(U_i\le p_u)
=
p_u,$ so the marginal Bernoulli means are preserved. This construction induces a highly structured dependence geometry across procedures. Indeed, for any pair \(u,v \in \mathcal{X}\) we have $\mathbb{P}(X_i(u)\neq X_i(v))
=
|p_u-p_v|$. Consequently, neighboring procedures exhibit extremely small pairwise disagreement, while procedures with substantially different success probabilities disagree more frequently.

We evaluate our proposed schemes, focusing on PEB
(Theorem~\ref{thm:pairwise-eb}) and the refined pairwise
Rademacher procedure
(Theorem~\ref{thm: refined Rademacher}).
For the latter, we use $B=10000$ Monte Carlo draws and replace
the exact complexity by
$\overline{\mathfrak R}_{\mathrm{pair,B}}$.
We allocate $\eta=0.01\delta$ to the Monte Carlo error and set
$\delta_1=0.8(\delta-\eta)$ and
$\delta_2=0.2(\delta-\eta)$, so that
$\delta_1+\delta_2+\eta=\delta$.
All reported Rademacher results incorporate this correction. We assess sensitivity to the allocation between $\delta_1$ and
$\delta_2$ at the end of this subsection.

In the synthetic comparisons, we restrict attention to procedures
that provide explicit finite-sample coverage guarantees under
the dependent Bernoulli model. In additional synthetic calibration
experiments, the asymptotically calibrated Kim--Ramdas
procedure~\cite{KimRamdas2025}, bootstrap-based model confidence
sets~\cite{HansenEtAl2011}, and the adaptively tuned
procedure of Zhang, Lee, and Lei~\cite{ZhangLeeLei2024}
each exhibit empirical coverage below the nominal level
in some configurations. Therefore, we omit these procedures
from the synthetic comparisons, where confidence-set sizes
are compared subject to the prescribed coverage requirement.

Among the finite-sample alternatives, we consider the
coordinate-wise EB benchmark~(\ref{EB}) and a Holm-style
sequential rank confidence set designed to control winner
inference through ordered empirical gaps.


The Holm procedure constructs rank-dependent thresholds  
\(
c_k
=
\sqrt{
{
2\log((A-1)/\alpha_k)
}/{n}
},
\)
with Holm-type significance allocation
\(
\alpha_k
=
{\delta}/({H_{A-1}(A-k+1)}),
\)
where $H_{A-1}=\sum_{m=1}^{A-1}1/m$ is the ${(A-1)}$st harmonic number. Then, it retains all competitors satisfying
\(
\hat p_{(1)}-\hat p_{(k)}\le c_k.
\)
This construction uses rank-dependent thresholds and
controls coverage without conditioning on the empirically
selected winner. A detailed description appears in Section SM$6$ of the Supplementary Material.

In addition, we compare against the Local Glivenko--Cantelli (LGC) based confidence procedure, which provides a dimension-free alternative to classical union-bound-based concentration \cite{CohenK23}. Specifically, the LGC procedure constructs a high-probability bound for $\ell_\infty$ norm. That is,
\(
\|\hat p-p\|_\infty
=
\max_{u\in \mathcal{X}}
|\hat p_u-p_u|
\le
T^{\mathrm{LGC}}(X^n),
\)
with probability $1-\delta$, where 
\[
T^{\mathrm{LGC}}(X^n)
=
16\sqrt{\frac{S(\hat p)}{n}}
+
\sqrt{\frac{8\log(2/\delta)}{n}}
+
\sqrt{\frac{\log(2/\delta)}{2n}},
\]
$S(\hat p)=\max_{1\le j\le A}\hat p_{(j)}\log(j+1)$
and $\hat p_{(1)}\ge\cdots\ge\hat p_{(A)}$
are the empirical means sorted in decreasing order. Notice that the first term corresponds to the localized Glivenko--Cantelli complexity estimate, while the remaining terms arise from concentration corrections.  
The LGC bound is converted into a valid winner confidence set through  $\hat p_t-\hat p_s
\le
2\|\hat p-p\|_\infty$ (see Section \ref{benchmark section}). Consequently, the LGC procedure yields the confidence set
\(
\mathcal{I}^{\mathrm{LGC}}
=
\left\{
u\; |\; 
\hat p_u
\ge
\hat p_{(1)}-2T^{\mathrm{LGC}}(X^n)
\right\}.
\)
Despite its dimension-free nature, the LGC framework remains fundamentally marginal rather than pairwise. Its complexity  depends only on the individual empirical means and does not directly exploit pairwise dependence or disagreement geometry between competing procedures. Indeed, its authors note that LGC may under-preform under highly correlated structures. 


In the first experiment we set $A=1000$, $\delta=0.05$ and examine the proposed inference schemes as $n$ increases. Then, we fix $n=1000$, $\delta=0.05$ and apply the different schemes as $A$ varies. Finally, we fix both $n=1000$ and $A=1000$ (with the same confidence level) and only modify the model's variance $\sigma$. For each setup we perform $1000$ independent Monte Carlo repetitions and report the averaged performance. For every repetition and every scheme we record: (i) the size of the confidence set $|\mathcal{I}(X^n)|$, (ii) the resulting confidence radius $D(X^n)$ when applicable, and (iii) whether the resulting confidence set covers $s$. Since PEB uses candidate-specific thresholds
$T_u^{\mathrm{PEB}}(X^n)$, the value reported in the ``Confidence
Radius'' column is their average over $u\in\mathcal X$. It is included
as a descriptive summary of the candidate-specific thresholds and
should not be interpreted as a uniform threshold defining the PEB
confidence set.

\begin{figure}[ht]
\centering
\includegraphics[width =0.9\textwidth,bb= 0 140 800 460,clip]{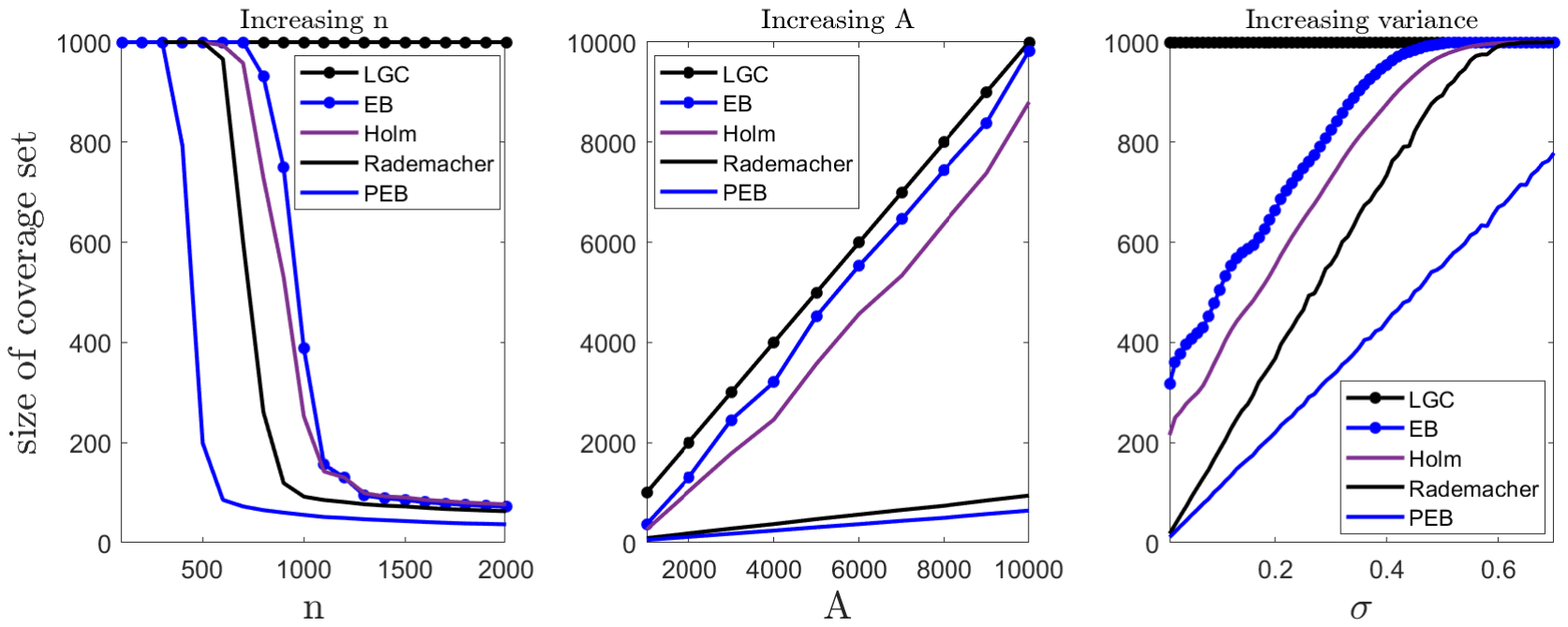}
\caption{Confidence set size in synthetic experiments}
\label{cofidence set}
\end{figure}
\begin{figure}[ht]
\centering
\includegraphics[width =0.95\textwidth,bb=  0 150 800 440,clip]{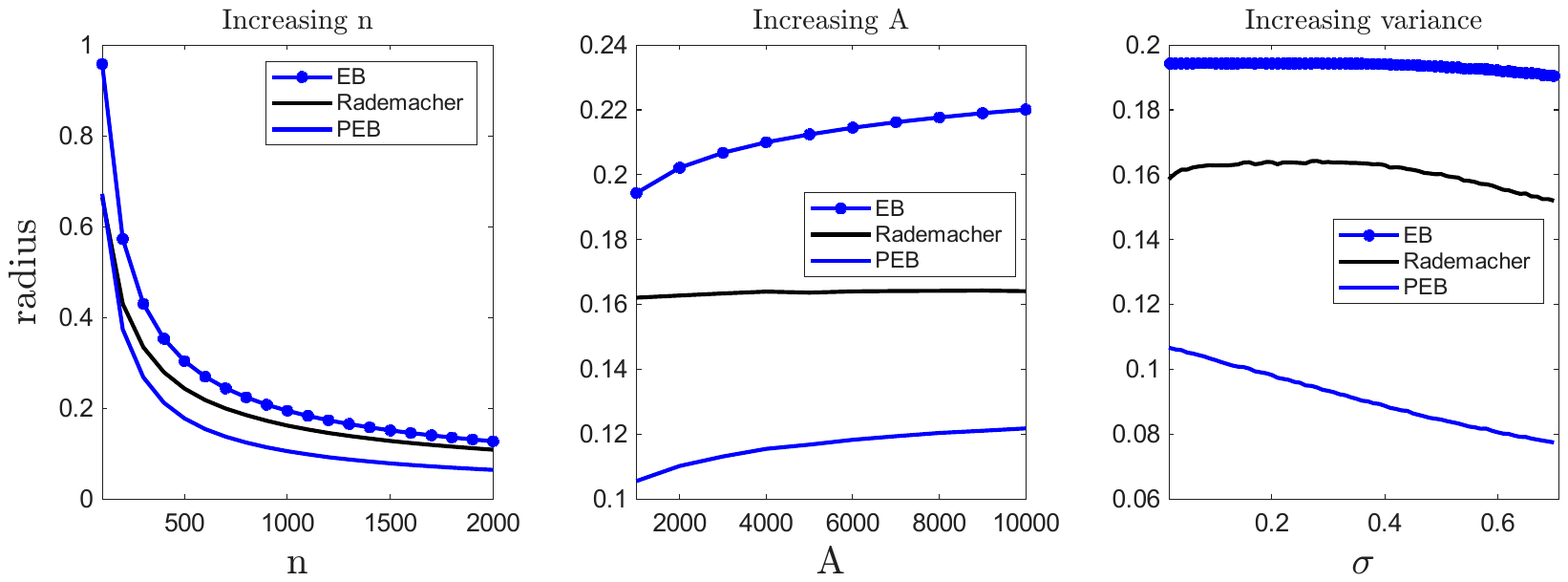}
\caption{Confidence radius in synthetic experiments}
\label{radius}
\end{figure}

Figure~\ref{cofidence set} and Figure~\ref{radius} summarize the resulting confidence set sizes and confidence radii. All procedures displayed in these figures achieve empirical
coverage of at least $0.98$ across the studied nested-error
settings, exceeding the nominal level $0.95$.

First, we observe that all methods improve as the sample size increases. However, the proposed pairwise procedures consistently produce substantially smaller confidence sets than the coordinate-wise alternatives, particularly in the moderate-sample regime where dependence adaptation is most beneficial. The PEB procedure achieves the sharpest confidence sets overall, while the Rademacher formulation remains competitive despite operating at a greater level of generality.

The increasing-\(A\) experiment highlights the main conceptual advantage of the Rademacher framework. While the coordinate-wise procedures deteriorate substantially as \(A\) grows, the Rademacher confidence radius remains nearly stable. In the present nested-error model, increasing \(A\) primarily introduces additional highly redundant neighboring procedures rather than fundamentally increasing inferential complexity. Consequently, the pairwise Rademacher complexity grows only mildly with \(A\), leading to nearly dimension-free  behavior.

Finally, increasing \(\sigma\) flattens the underlying mean profile and enlarges the collection of near-optimal procedures. As a result, all methods naturally produce larger confidence sets. Nevertheless, the proposed pairwise procedures continue to exhibit substantially sharper inferential resolution.

We also examine sensitivity to the confidence-budget split in
Theorem~\ref{thm: refined Rademacher}.
Using the same nested Bernoulli model with $n=A=1000$,
$\sigma=0.05$, and $\delta=0.05$, we vary
$\gamma\in\{0.2,0.5,0.8,0.9,0.95\}$ and set
$\delta_1=\gamma(\delta-\eta)$ and
$\delta_2=(1-\gamma)(\delta-\eta)$.
We retain $B=10000$ and $\eta=0.01\delta$.
Across $1000$ independent repetitions, we reuse the same
observations and Monte Carlo complexity estimate for every
split within each repetition.
Table~\ref{tab:split_sensitivity} reports the mean confidence
radius and mean confidence set size.

\begin{table}[ht]
\centering
\caption{Sensitivity of the refined pairwise Rademacher
procedure to the confidence-budget split.}
\label{tab:split_sensitivity}
\begin{tabular}{ccc}
\hline
$\gamma$ & Mean radius & Mean set size \\
\hline
$0.20$ & 0.168 & 97.11 \\
$0.50$ & 0.161 & 90.83 \\
$0.80$ & \textbf{0.159} & \textbf{90.29} \\
$0.90$ & 0.162 & 92.03 \\
$0.95$ & 0.165 & 95.33 \\
\hline
\end{tabular}
\end{table}

The results support $\gamma=0.8$ as a practical default.
For $\gamma\in\{0.5,0.8,0.9\}$, the mean radius and mean
confidence set size differ from their values at $\gamma=0.8$
by at most $1.89\%$ and $1.93\%$, respectively.
Thus, performance is relatively insensitive to the split
over this range in the examined setting.

\subsection{Real-World Experiments}

Next, we illustrate our results in real-world experiments.  In the first experiment we evaluate the proposed methods on a large-scale real-world comparative study based on the IMDb movie-review sentiment dataset\footnote{\url{https://ai.stanford.edu/~amaas/data/sentiment/}}. The experiment is designed to mimic a realistic model-selection scenario involving a very large family of highly dependent candidate procedures arising from a continuous regularization path. The dataset consists of \(25{,}000\) labeled training reviews and \(25{,}000\) labeled test reviews, evenly split between positive and negative sentiment classes. Whenever candidate procedures are fitted from data, they are trained
using a training sample and evaluated on an independent test
sample. Conditional on the training sample, the fitted procedures are
therefore treated as fixed, and the observations in the test sample
satisfy the assumptions of the confidence-set results. We consider a family of sparse logistic-regression classifiers generated along an \(\ell_1\)-regularization path. Specifically, we fit $A=1000$ 
lasso-logistic models with $\ell_1$ regularization parameter
$\lambda\in\Lambda$ where \(\Lambda\) denotes the automatically generated regularization path. For each value of \(\lambda\), the resulting classifier is evaluated on the independent test-set. Defining
$X_i(u)
=
\mathbf1\{\text{classifier }u\text{ correctly classifies review }i\},$
we obtain a simultaneously observed Bernoulli vector
$X_i=X_i(1),\dots,X_i(A)
\in\{0,1\}^A$  for every test sample \(i\), and $\hat p_u=(1/n)\sum_{i=1}^n X_i(u)$ is the test accuracy of the classifier $u$. This construction naturally induces extremely strong dependence across procedures. 

We compare the proposed methods against the same competing
baselines considered in the synthetic experiments.
We additionally include the asymptotic procedure of
Kim and Ramdas~\cite{KimRamdas2025} (KR) as a practical and common 
benchmark. All methods are evaluated at nominal confidence
level $1-\delta=0.95$.
Table~\ref{tab:imdb_results} summarizes the results.
For Holm, the confidence-radius entries are omitted because
the procedure does not provide a common threshold on the
empirical gaps $\hat p_{(1)}-\hat p_u$.


\begin{table}[ht]
\centering
\caption{Confidence set comparison on the IMDb lasso-path experiment.}
\label{tab:imdb_results}
\begin{tabular}{lcc}
\toprule
Method & Confidence Set Size & Confidence Radius \\
\midrule
Empirical Bernstein (EB) & 444 & 0.0311 \\
Holm Sequential Procedure & 595 & --- \\
Pairwise Rademacher & 526 & 0.0361 \\
Kim--Ramdas (KR) & 495 & 0.0325 \\
Pairwise Empirical Bernstein (PEB) & 182 & 0.0112 \\
\bottomrule
\end{tabular}
\end{table}

\begin{figure}[ht]
\centering
\includegraphics[width =1\textwidth,bb=  0 150 820 445,clip]{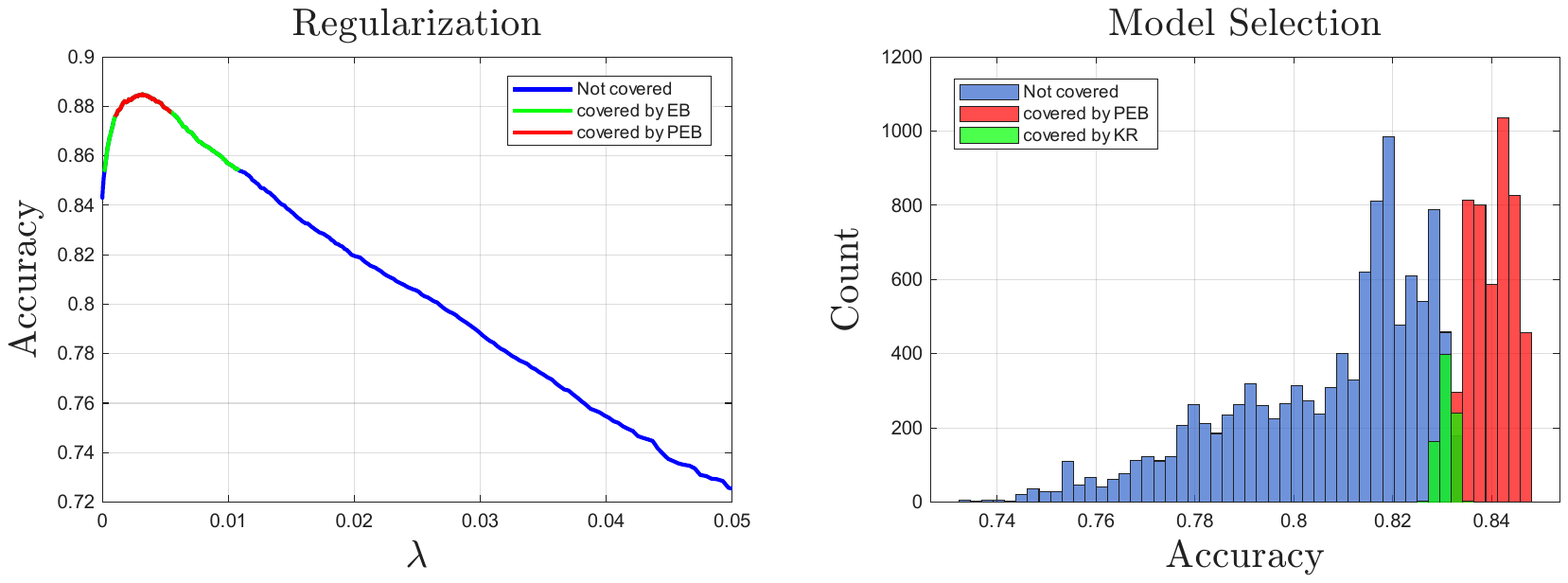}
\caption{Real-world experiments}
\label{real world}
\end{figure}

The IMDb experiment highlights several important aspects of the proposed pairwise framework. First, the PEB procedure achieves by far the smallest confidence set and the
smallest reported average candidate-specific threshold among the
compared methods. This behavior is fully consistent with the structure of the experiment: neighboring lasso models along the regularization path produce extremely similar predictions, resulting in very small pairwise disagreement probabilities and therefore sharply reduced pairwise empirical variances. The coordinate-wise EB performs substantially worse, producing a confidence set more than twice as large as PEB. This reflects the intrinsic limitation of marginal concentration methods in highly dependent settings. The pairwise Rademacher produces considerably larger confidence sets than PEB in this regime. This behavior is not surprising. The Rademacher approach is designed primarily as a highly general complexity-based framework capable of handling potentially infinite or continuously parameterized procedure classes without explicit dependence on cardinality \(A\). The Holm confidence set retains $595$ of the $1000$
candidates. The KR procedure retains $495$ candidates, fewer than the
pairwise Rademacher procedure but substantially more than
PEB, which retains $182$ candidates. The LGC scheme is omitted from the table as being  overly conservative.  Finally, we provide a simple visualization of our results. The left panel of Figure \ref{real world} illustrates the regularization path, where the red region corresponds to models covered by PEB and the green region is to the second best scheme (EB). 

Our second real-world experiment studies an extreme model-selection regime based on exhaustive subset enumeration on the Adult Income dataset\footnote{\url{https://archive.ics.uci.edu/dataset/2/adult}}. The dataset consists of demographic and socioeconomic variables used to predict whether annual income exceeds \$50K. After standard preprocessing and removal of missing values, we construct a logistic-regression model for every non-empty subset of the original predictors. Specifically, letting $d=14$ denote the number of original covariates, we enumerate all
$A=2^{14}-1=16383$ non-empty feature subsets. The logistic-regression models are fitted on a $50\%$ training portion of the
Adult dataset and evaluated on a disjoint test portion. All confidence
sets are constructed using only the test observations. For each fitted model \(u\), we define $X_i(u)$ as a correct classification event.  This experiment generates an extremely large and highly dependent procedure family.  The resulting confidence set sizes and confidence radii are summarized in Table~\ref{tab:adult_results}. 
\begin{table}[ht]
\centering
\caption{Confidence set comparison for the Adult Income full-enumeration experiment.}
\label{tab:adult_results}
\begin{tabular}{lcc}
\toprule
Method & Confidence Set Size & Confidence Radius \\
\midrule
Empirical Bernstein (EB) & 12101 & 0.0415 \\
Holm Sequential Procedure & 13659 & --- \\
Pairwise Rademacher & 12471 & 0.0542 \\
Kim--Ramdas (KR) & 5614 & 0.0173 \\
Pairwise Empirical Bernstein (PEB) & 4815 & 0.0165 \\
\bottomrule
\end{tabular}
\end{table}

The results again strongly favor the PEB procedure. In particular, PEB produces the smallest confidence set,
retaining $4815$ candidates, compared with $5614$ for KR.
Both procedures substantially improve on the coordinate-wise
EB and Holm procedures. The pairwise Rademacher procedure remains considerably more conservative in this finite-sample setting, but this behavior must be interpreted in light of its substantially greater generality as it does not rely on finite-cardinality assumptions.  Finally, the right panel of Figure \ref{real world} provides a histogram analysis, comparing the best performing scheme (PEB) with the runner-up (KR). 

Our final experiment studies a large-scale recommendation setting based on the MovieLens dataset\footnote{\url{https://grouplens.org/datasets/movielens/25m/}}. The MovieLens dataset consists of user ratings for movies together with associated genre labels. We convert the original rating data into Bernoulli preference observations by declaring a movie to be ``liked'' whenever its rating is at least $4$ out of $5$. Each movie is associated with one or more genres drawn from a collection $\mathcal{G}$ of $19$ possible genres (for example, \textit{Drama, Comedy, Sport} and so on). We construct procedures corresponding to genre combinations. Specifically, for every non-empty subset $\mathcal{S}\subseteq\mathcal G$,
we define the corresponding candidate as the event that a user positively rated at least one movie whose genre set contains all genres in \(\mathcal{S}\). Thus each candidate represents a genuine combinatorial preference class extracted directly from the observed movie metadata. Enumerating all non-empty genre combinations yields $A=2^{19}-1=524287$ candidate procedures. As above, for every user \(i\), we define 
\(
X_i(u)
=
\mathbf1\{\text{user }i\text{ liked at least one movie in genre combination }u\},
\)
producing a simultaneously observed Bernoulli vector. We evaluate the same collection of competing methods considered in the previous experiments and report results both for a random subsample of \(1000\) users and for the full MovieLens dataset. The genre-combination candidates are fixed before evaluating the users.
We treat users as the independent observational units. The resulting confidence set sizes and radii are summarized in Table~\ref{tab:movielens_results}.

\begin{table}[ht]
\centering
\caption{Confidence set comparison for the MovieLens
genre-combination experiment.}
\label{tab:movielens_results}
\begin{tabular}{llcc}
\toprule
Dataset & Method &
\makecell{Confidence Set\\ Size} &
\makecell{Confidence\\ Radius} \\
\midrule
\multirow{5}{*}{1000 users}
& Empirical Bernstein (EB) & 38 & 0.2625 \\
& Holm Sequential Procedure & 35 & --- \\
& Pairwise Rademacher & 19 & 0.1052 \\
& Kim--Ramdas (KR) & 20 & 0.1101 \\
& Pairwise Empirical Bernstein (PEB) & 18 & 0.1012 \\
\midrule
\multirow{5}{*}{All users}
& Empirical Bernstein (EB) & 2 & 0.0149 \\
& Holm Sequential Procedure & 3 & --- \\
& Pairwise Rademacher & 2 & 0.028 \\
& Kim--Ramdas (KR) & 1 & 0.0024 \\
& Pairwise Empirical Bernstein (PEB) & 1 & 0.0022 \\
\bottomrule
\end{tabular}
\end{table}

The experiment demonstrates the applicability of the proposed
procedures to a combinatorial family containing more than half
a million candidates. For $1000$ users, PEB yields the smallest
confidence set, retaining $18$ candidates, followed by the pairwise
Rademacher procedure with $19$. KR retains $20$ candidates.
On the full dataset, PEB and KR each retain a single
candidate (\textit{Drama}, with $\hat p_{(1)}=0.9859$),
whereas coordinate-wise EB and the pairwise Rademacher
procedure each retain two candidates. Thus, all these procedures yield
small confidence sets when the full dataset is available.


\section{Discussion and Conclusions}
In this work we develop a new framework for winner inference under dependent Bernoulli observations based on pairwise variance and pairwise complexity adaptation. Our main contribution is the observation that winner inference is fundamentally governed by pairwise comparisons and therefore can often be controlled far more sharply through disagreement geometry than through classical coordinate-wise concentration. This perspective leads to new pairwise EB procedures for finite collections of procedures and new pairwise Rademacher bounds that naturally extend to large or even infinite candidate classes. The resulting methods recover the classical
$\sqrt{\log A/n}$ worst-case scaling for finite candidate classes while
substantially improving confidence set resolution in highly dependent or redundant regimes. For threshold confidence sets, the lower bound shows that this dependence on $A$ and $n$ is unavoidable up to universal constants in the non-saturated regime $\log A\lesssim n$.
The empirical results support this picture across synthetic experiments, regularization-path selection, exhaustive  model selection, and large-scale recommendation systems.

Several directions remain open for future work. These include extending
the framework to adaptive sequential settings, developing sharper
localized complexity measures, and treating unbounded losses under
suitable moment or tail assumptions. For binary observations, a further
direction is to exploit the discrete distribution of the pairwise
differences to seek sharper confidence thresholds than those obtained
from general bounded-variable concentration inequalities.
More broadly, we believe that the present work highlights the importance of pairwise statistical geometry as a central organizing principle for post-selection inference in modern large-scale comparative studies.

\bibliographystyle{siamplain}
\bibliography{references}

\end{document}


\maketitle

\section{A Proof for Theorem $1$}\label{SM1}

Fix any $s\in\arg\max_{u\in\mathcal{X}}p_u$ independently
of the observed sample, and define
$Y_i(v)=X_i(v)-X_i(s)$ for every $v=1,\ldots,A$.
Then $Y_i(v)\in[-1,1]$ and  $\mathbb E(Y_i(v)) = p_v-p_s$. Furthermore, $\frac1n
\sum_{i=1}^n
Y_i(v)
=
\hat p_v-\hat p_s$. Define the empirical variance
\[
\hat V(Y^n(v)) =
\frac1{n-1}
\sum_{i=1}^n
\left(Y_i (v)
-
\frac1n\sum_{j=1}^n Y_j(v)
\right)^2
\]
and observe that $\hat V(Y^n(v))=\hat V_{v,s}(X^n)$, following (4.5) in the main text. 

Let us now utilize the EB bound, following the derivation of  \cite{maurer2009empirical}. Consider a vector of $n$ independent variables $Z^n=Z_1,...,Z_n$ such that $Z_i \in [0,1]$. The one-sided empirical Bernstein (EB) bound  suggests that 
\begin{align}\label{EB bound original}
    \mathbb{E}(Z)-\frac{1}{n}\sum_{i=1}^nZ_i\leq \sqrt{
\frac{2\hat{V}(Z^n)\log(2/\delta)}{n}
}
+
\frac{7\log(2/\delta)}{3(n-1)}
\end{align}
with probability $1-\delta$, where $\hat{V}(Z^n)=1/(n-1)\sum_{i=1}^n(Z_i-\bar{Z})^2$ is the sample variance (see Theorem $4$ of \cite{maurer2009empirical}). Replacing $Z$ with $1-Z$ shows that the CI is symmetric around $\mathbb{E}(Z)$ \cite{maurer2009empirical}. This leads to the well-known two-sided EB concentration inequality. 

Let us now apply the empirical Bernstein inequality (\ref{EB bound original}) to the vector  $Y^n(v)$. Notice that (\ref{EB bound original}) considers $Z_i\in[0,1]$ while $Y_i(v)\in[-1,1]$. Yet, it is immediate to apply a linear mapping $(1-Y_i(v))/2$ to obtain,
\[
(\hat p_v-\hat p_s)-(p_v-p_s)
\le
\sqrt{
\frac{
2\hat V_{v,s}(X^n)\log(2/\eta)
}{
n
}
}
+
\frac{
14\log(2/\eta)
}{
3(n-1)
}.
\]
with probability  \(1-\eta\). Set $\eta = {\delta}/{A}$. Applying a union bound over all \(v=1,\dots,A\), we get that with probability 
\(1-\delta\),
\[
(\hat p_v-\hat p_s)-(p_v-p_s)
\le
\sqrt{
\frac{
2\hat V_{v,s}(X^n)\log(2A/\delta)
}{
n
}
}
+
\frac{
14\log(2A/\delta)
}{
3(n-1)
},
\]
simultaneously for all \(v=1,...,A\).
Now let $t\in\arg\max_{u\in\mathcal{X}}\hat p_u$ be selected
using the fixed tie-breaking rule specified in the main text.
Therefore,
\[
\hat p_t-\hat p_s
=
\bigl(
(\hat p_t-\hat p_s)-(p_t-p_s)
\bigr)
+
(p_t-p_s)
\le
(\hat p_t-\hat p_s)-(p_t-p_s).
\]
Applying the simultaneous bound with \(v=t\),
\[
\hat p_t-\hat p_s
\le
\sqrt{
\frac{
2\hat V_{t,s}(X^n)\log(2A/\delta)
}{
n
}
}
+
\frac{
14\log(2A/\delta)
}{
3(n-1)
}.
\]
Let us now look at the collection of all $u$ such that 
\[
\hat p_t-\hat p_u
\le
\sqrt{
\frac{
2\hat V_{t,u}(X^n)\log(2A/\delta)
}{
n
}
}
+
\frac{
14\log(2A/\delta)
}{
3(n-1)
}.
\]
By construction, this collection contains $s$ with probability $1-\delta$. Hence, by definition of \(\mathcal{I}^{\text{PEB}}(X^n)\), we have $\mathbb{P}(s\in \mathcal{I}^{\text{PEB}}(X^n))
\ge
1-\delta$.

\section{A Proof for Theorem $2$}

Since $p_u-p_s\leq0$ for every $u\in\mathcal X$, we have that 
\[
\begin{aligned}
\hat p_{(1)}-\hat p_s
&=
\sup_{u\in\mathcal X}(\hat p_u-\hat p_s)\leq
\sup_{u\in\mathcal X}
\left\{
(\hat p_u-\hat p_s)-(p_u-p_s)
\right\}\leq
\sup_{u,v\in\mathcal X}
\left\{
(\hat p_u-\hat p_v)-(p_u-p_v)
\right\}.
\end{aligned}
\]

Define
\[
Z=
\sup_{u,v\in \mathcal{X}}
\left\{
(\hat p_u-\hat p_v)-(p_u-p_v)
\right\}.
\]
It remains to bound \(Z\) from above. We first bound \(\mathbb E (Z)\). Let $\tilde{X}^n$ be an independent copy of the sample. Define
\[
\tilde{p}_u = \frac1n\sum_{i=1}^n \widetilde X_i(u).
\]
Since \(\mathbb E(\tilde{p}_u)=p_u\), we have $p_u-p_v=\mathbb E_{\tilde{X}}(\tilde{p}_u-\tilde{p}_v)$. Thus
\[
Z
=
\sup_{u,v \in \mathcal{X}}
\left\{
(\hat p_u-\hat p_v)
-
\mathbb E_{\tilde{X}}(\tilde{p}_u-\tilde{p}_v)
\right\}=\sup_{u,v \in \mathcal{X}}
\mathbb E_{\tilde{X}}\left(
(\hat p_u-\hat p_v)
-
\mathbb (\tilde{p}_u-\tilde{p}_v)
\right).
\]
By definition, $(\hat p_u-\hat p_v)
-(\tilde{p}_u-\tilde{p}_v)\leq \sup_{u,v\in\mathcal{X}}\left((\hat p_u-\hat p_v)
-(\tilde{p}_u-\tilde{p}_v)\right)$. Taking the expectations on both sides yields $\mathbb{E}_{\tilde{X}}\left((\hat p_u-\hat p_v)
-(\tilde{p}_u-\tilde{p}_v)\right)\leq \mathbb{E}_{\tilde{X}}\sup_{u,v\in\mathcal{X}}\left\{(\hat p_u-\hat p_v)
-(\tilde{p}_u-\tilde{p}_v)\right\}$ for every $u,v\in \mathcal{X}$. This means $$\sup_{u,v\in\mathcal{X}}\mathbb{E}_{\tilde{X}}\left((\hat p_u-\hat p_v)
-(\tilde{p}_u-\tilde{p}_v)\right)\leq \mathbb{E}_{\tilde{X}}\sup_{u,v\in\mathcal{X}}\left\{(\hat p_u-\hat p_v)
-(\tilde{p}_u-\tilde{p}_v)\right\}.$$ It follows that
\begin{align}
\mathbb E (Z)=&
\mathbb{E}_X\sup_{u,v \in \mathcal{X}}
E_{\tilde{X}}\left(
(\hat p_u-\hat p_v)
-
\mathbb (\tilde{p}_u-\tilde{p}_v)
\right)\le \mathbb E_{X,\widetilde X}
\sup_{u,v \in \mathcal{X}}
\left\{
(\hat p_u-\hat p_v)-(\widetilde p_u-\widetilde p_v)
\right\}.
\end{align}
Expanding the empirical means,
\[
\mathbb E(Z)
\le
\mathbb E_{X,\widetilde X}
\sup_{u,v \in \mathcal{X}}
\frac1n\sum_{i=1}^n
\left(
(X_i(u)-X_i(v))
-
(\tilde{X}_i(u)-\tilde{X}_i(v))
\right).
\]
We now introduce independent Rademacher variables, $\sigma_1,\dots,\sigma_n$ where 
$\mathbb{P}(\sigma_i=1)=\mathbb{P}(\sigma_i=-1)=1/2$,
independent of both samples. Since the pair $(X_i(u),\tilde{X}_i(u))$ has the same distribution as $(\tilde{X}_i(u),X_i(u))$, multiplying each difference by \(\sigma_i\) does not change the distribution. Therefore,
\[
\mathbb E(Z)
\le
\mathbb E_{X,\widetilde X,\sigma}
\sup_{u,v \in \mathcal{X}}
\frac1n\sum_{i=1}^n
\sigma_i
\left(
(X^{(i)}_u-X^{(i)}_v)
-
(\widetilde X^{(i)}_u-\widetilde X^{(i)}_v)
\right).
\]
Using the triangle inequality for the supremum,
\[
\sup_{u,v}(A_{u,v}-B_{u,v})
\le
\sup_{u,v}A_{u,v}
+
\sup_{u,v}(-B_{u,v}),
\]
we get
\[
\mathbb E(Z)
\le
\mathbb E_{X,\sigma}
\sup_{u,v\in \mathcal{X}}
\frac1n\sum_{i=1}^n
\sigma_i(X_i(u)-X_i(v))
+
\mathbb E_{\tilde X,\sigma}
\sup_{u,v\in \mathcal{X}}
\frac1n\sum_{i=1}^n
(-\sigma_i)(\tilde X_i(u)-\tilde X_i(v)).
\]
Since \(-\sigma_i\) has the same distribution as \(\sigma_i\), and since
\(\widetilde X\) has the same distribution as \(X\), the two terms are equal. Hence
\[
\mathbb E(Z)
\le
2\,
\mathbb E_X
\mathbb E_\sigma
\left(
\sup_{u,v}
\frac1n\sum_{i=1}^n
\sigma_i(X^{(i)}_u-X^{(i)}_v)
\,
\right).
\]
By definition,
\[
\widehat{\mathfrak R}_{\mathrm{pair}}
=
\mathbb E_\sigma
\left(
\sup_{u,v \in\mathcal{X}}
\frac1n\sum_{i=1}^n
\sigma_i(X_i(u)-X_i(v))
\,\middle|\,
X^n
\right).
\]
Therefore,
\[
\mathbb E(Z)\le 2\,\mathbb E\left(\widehat{\mathfrak R}_{\mathrm{pair}}\right).
\]
Next we turn this expectation bound into a high-probability bound. First, consider \(Z\). If one observation \(X_i\) is replaced by another vector$X'_i\in\{0,1\}^A$, then for every pair \(u,v\),
$X_i(u)-X_i(v)\in[-1,1]$. Therefore the empirical average
$\frac1n\sum_{i=1}^n(X_i(u)-X_i(v))$
can change by at most \(2/n\). Taking a supremum over \(u,v \in\mathcal{X}\) cannot increase this sensitivity, so \(Z\) changes by at most \(2/n\) when one sample vector is changed. Hence, by McDiarmid's inequality, with probability at least \(1-\delta/2\),
\[
Z
\le
\mathbb E(Z)
+
\sqrt{\frac{2\log(2/\delta)}{n}}.
\]
Second, consider $
\widehat{\mathfrak R}_{\mathrm{pair}}$. If one observation \(X_i\) is replaced, then for every fixed Rademacher sequence \(\sigma\) and every pair \(u,v\), the quantity
$\frac1n\sum_{i=1}^n
\sigma_i(X_i(u)-X_i(v))$ changes by at most \(2/n\). Therefore the supremum over \(u,v \in \mathcal{X}\) changes by at most \(2/n\), and after averaging over \(\sigma\), the value of
\(\widehat{\mathfrak R}_{\mathrm{pair}}\) also changes by at most \(2/n\). Applying McDiarmid again, with probability at least \(1-\delta/2\),
\[
\mathbb E\widehat{\mathfrak R}_{\mathrm{pair}}
\le
\widehat{\mathfrak R}_{\mathrm{pair}}
+
\sqrt{\frac{2\log(2/\delta)}{n}}.
\]
Combining the two high-probability events, which by the union bound hold simultaneously with probability at least \(1-\delta\), we obtain
\[
Z
\le
\mathbb E(Z)
+
\sqrt{\frac{2\log(2/\delta)}{n}}
\]
and
\[
\mathbb E(Z)
\le
2\mathbb E\left(\widehat{\mathfrak R}_{\mathrm{pair}}
\right)\le
2\widehat{\mathfrak R}_{\mathrm{pair}}
+
2\sqrt{\frac{2\log(2/\delta)}{n}}.
\]
Therefore,
\[
Z
\le
2\widehat{\mathfrak R}_{\mathrm{pair}}
+
3\sqrt{\frac{2\log(2/\delta)}{n}}.
\]
Finally, since
\[
\hat p_{(1)}-\hat p_s\le Z,
\]
we conclude that, with probability at least \(1-\delta\),
\[
\hat p_{(1)}-\hat p_s
\le
2\widehat{\mathfrak R}_{\mathrm{pair}}
+
3\sqrt{\frac{2\log(2/\delta)}{n}},
\]
which concludes the proof.

\section{A Proof for Proposition $3$}

Observe that 
$$
\widehat{\mathfrak R}_{\mathrm{pair}}
=
\mathbb{E}_\sigma
\left(
\sup_{u\in \mathcal{X}} \frac{1}{n}\langle \sigma, X(u) \rangle
-
\inf_{v\in\mathcal{X}} \frac{1}{n}\langle \sigma, X(v) \rangle
\right|X^n).$$
Using the inequality $\sup_u a_u - \inf_v a_v \le 2\sup_u |a_u|$,
we obtain
\[
\widehat{\mathfrak R}_{\mathrm{pair}}
\le
2\,\mathbb{E}_\sigma
\left(
\sup_{u\in \mathcal{X}}
\left|
\frac{1}{n}\langle \sigma, X(u) \rangle
\right|\bigg|X^n
\right).
\]
To bound the right-hand side, we use Massart’s finite-class lemma.
Consider the symmetrized class
\[
\mathcal{A}
=
\{z_1,\dots,z_A,-z_1,\dots,-z_A\}.
\]
Then
\[
\sup_{a \in \mathcal{A}} \langle \sigma, a \rangle
=
\sup_{u=1,...,A} |\langle \sigma, z_u \rangle|.
\]
Going back to our problem,  Massart’s lemma gives
\[
\mathbb{E}_\sigma \left(
\sup_{u\in\mathcal{X}} |\langle \sigma, X(u) \rangle|\bigg| X^n
\right)\le
\sqrt{2\log(2A)} \cdot \sup_{u\in \mathcal{X}} \|X(u)\|_2.
\]
Now,
$\|X(u)\|_2^2
=
\sum_{i=1}^n X_i(u)^2
=
\sum_{i=1}^n X_i(u)
\le n$. Thus $\max_{u\in \mathcal{X}} \|X(u)\|_2 \le \sqrt{n}$.
Combining the above inequalities, 
$\mathbb{E}_\sigma \left(
\max_{u\in \mathcal{X}} |\langle \sigma, x_u \rangle|
\right|X^n)\le
\sqrt{2\log(2A)} \cdot \sqrt{n}$. Therefore,
\[
\widehat{\mathfrak R}_{\mathrm{pair}}
\le
\frac{2}{n}
\cdot
\sqrt{2\log(2A)} \cdot \sqrt{n}
=
2\sqrt{\frac{2\log(2A)}{n}}.
\]

\section{A proof for Theorem $4$}
Theorem $2$ of Bartlett, Bousquet and Mendelson \cite{bartlett2002localized}  suggests the following. Let \(X_1,\dots,X_n\) be i.i.d. observations distributed according to a probability measure \(P\), and let \(\mathcal F\) be a class of measurable functions satisfying
$|f(x)|\le1$ for all $f\in\mathcal F$. Let \(\sigma_1,\dots,\sigma_n\) be independent Rademacher random variables,
independent of the sample, i.e.
$\mathbb{P}(\sigma_i=1)=\mathbb{P}(\sigma_i=-1)=\frac12$. Define the empirical Rademacher process $
Z
=
\mathbb E_\sigma
\left(
\sup_{f\in\mathcal F}
\sum_{i=1}^n
\sigma_i f(X_i)
|X^n\right)$
or $Z
=
\mathbb E_\sigma
\left(
\sup_{f\in\mathcal F}
\left|
\sum_{i=1}^n
\sigma_i f(X_i)
\right|\big|X^n
\right)$. Then for every \(x\ge0\),
\[
\mathbb{P}\left(
Z
\ge
\mathbb EZ
+
\sqrt{
2x\,\mathbb EZ
}
+
\frac{x}{3}
\right)
\le
e^{-x}\quad 
\text{and}\quad 
\mathbb{P}\left(
Z
\le
\mathbb EZ
-
\sqrt{
2x\,\mathbb EZ
}
\right)
\le
e^{-x}.
\]
Let us go back to our problem. Define
$f_{u,v}(x)=x_u-x_v$ for every $u,v\in\mathcal{X}$. 
Let $\mathcal F_{\mathrm{pair}}
=
\{f_{u,v}:1\le u,v\in\mathcal{X}\}$.
For independent Rademacher variables \(\sigma_1,\ldots,\sigma_n\), define
\[
R_n(u,v)
=
\frac1n\sum_{i=1}^n \sigma_i f_{u,v}(X_i)
=
\frac1n\sum_{i=1}^n \sigma_i
\bigl(X_i(u)-X_i(v)\bigr).
\]
The empirical pairwise Rademacher complexity is
\[
\widehat{\mathfrak R}_{\mathrm{pair}}
=
\mathbb E_\sigma
\left(
\sup_{ u,v \in \mathcal{X}} R_n(u,v)
\;\middle|\;
X^n
\right).
\]

The BBM theorem applies to a class \(\mathcal F\) satisfying $|f(x)|\le 1$ for all $f\in\mathcal F$. In our case, $f_{u,v}(x)=x_u-x_v\in\{-1,0,1\}$. Hence $
|f_{u,v}(x)|\le 1$. Thus the boundedness assumption is satisfied. Theorem $2$ is stated for the quantity
\[
Z
=
\mathbb E_\sigma
\left(
\sup_{f\in\mathcal F}
\sum_{i=1}^n \sigma_i f(X_i)
\;\middle|\;
X^n
\right).
\]
Our definition of \(\widehat{\mathfrak R}_{\mathrm{pair}}\) yields
$Z_{\mathrm{pair}}
=
n\widehat{\mathfrak R}_{\mathrm{pair}}$. Hence, for every $x\geq 0$ we have 
\begin{align}\label{ineq2}
\mathbb{P}\left(
\widehat{\mathfrak R}_{\mathrm{pair}}
\le
\mathbb E(\widehat{\mathfrak R}_{\mathrm{pair}})
-
\sqrt{\frac{
2x\,\mathbb E(\widehat{\mathfrak R}_{\mathrm{pair}})
}{n}}
\right)
\le
e^{-x}.
\end{align}
The above inequality (\ref{ineq2}) yields that with probability $1-\exp(-x)$, we have
$\widehat{\mathfrak R}_{\mathrm{pair}}
\ge
\mathbb E(\widehat{\mathfrak R}_{\mathrm{pair}})
-
\sqrt{{
2x\,\mathbb E(\widehat{\mathfrak R}_{\mathrm{pair}})
}/{n}}$.
Solving for $\mathbb E(\widehat{\mathfrak R}_{\mathrm{pair}})$ we obtain 
\[
\mathbb E(\widehat{\mathfrak R}_{\mathrm{pair}})
\le
\left(
\sqrt{\widehat{\mathfrak R}_{\mathrm{pair}}+\frac{x}{2n}}
+
\sqrt{\frac{x}{2n}}
\right)^2
\]
that with probability $1-\exp(-x)$. Following the proof of Theorem $2$, we set $$Z
=
\sup_{u,v\in \mathcal{X}}
\left\{
(\hat p_u-\hat p_v)-(p_u-p_v)
\right\}.$$ By McDiarmid's inequality, for every
\(x_1>0\)
\[
Z
\le
\mathbb E(Z)
+
\sqrt{\frac{2x_1}{n}}.
\]
with probability \(1-e^{-x_1}\).
Theorem $2$ shows that $\mathbb E(Z)
\le
2\mathbb E(\widehat{\mathfrak R}_{\mathrm{pair}})$. Now fix a data-independent split
$\delta_1+\delta_2=\delta$, where $\delta_1,\delta_2>0$. Applying McDiarmid to \(Z\) with \(x_1=\log(1/\delta_1)\), and applying the inverted
Bartlett--Bousquet--Mendelson bound with \(x=\log(1/\delta2)\), both events hold
simultaneously with probability at least \(1-\delta_1-\delta_2=1-\delta\).
On this event,
\[
\hat p_{(1)}-\hat p_s\leq Z
\le
2
\left(
\sqrt{
\widehat{\mathfrak R}_{\mathrm{pair}}
+\frac{\log(1/\delta_2)}{2n}
}
+
\sqrt{\frac{\log(1/\delta_2)}{2n}}
\right)^2
+
\sqrt{\frac{2\log(1/\delta_1)}{n}}
\]
which proves the theorem.

\medskip
\noindent\textbf{Monte Carlo approximation.}
Conditional on $X^n$, define
\[
\widehat{\mathfrak R}_{\mathrm{pair,B}}
=
\frac{1}{B}\sum_{b=1}^B
\sup_{u,v\in\mathcal{X}}
\frac{1}{n}\sum_{i=1}^n
\sigma_i^{(b)}\bigl(X_i(u)-X_i(v)\bigr).
\]
Its conditional expectation over the Monte Carlo signs equals
$\widehat{\mathfrak R}_{\mathrm{pair}}$.
Changing one sign $\sigma_i^{(b)}$ changes the expression inside
the corresponding supremum by at most $2/n$, uniformly over
$u,v\in\mathcal{X}$, since
$|X_i(u)-X_i(v)|\le 1$.
Thus, the supremum changes by at most $2/n$, and the full
estimator changes by at most $2/(nB)$. Applying the lower-tail form of McDiarmid's inequality to the
$nB$ independent signs yields, for every $\varepsilon>0$,
\[
\mathbb{P}_{\sigma}\!\left(
\widehat{\mathfrak R}_{\mathrm{pair}}
-
\widehat{\mathfrak R}_{\mathrm{pair,B}}
\ge \varepsilon
\,\middle|\,X^n
\right)
\le
\exp\!\left(
-\frac{2\varepsilon^2}{nB(2/(nB))^2}
\right)
=
\exp\!\left(-\frac{nB\varepsilon^2}{2}\right).
\]
Setting
$\varepsilon=\sqrt{2\log(1/\eta)/(nB)}$
gives the stated conditional upper confidence bound.
Averaging over $X^n$ shows that its unconditional failure
probability is also at most $\eta$.

Both radii in Theorems~2 and~4 are nondecreasing in the
Rademacher complexity. Therefore, replacing the exact complexity
by this upper confidence bound and reserving $\eta$ of the total
failure probability for Monte Carlo error yields coverage at least
$1-\delta$ jointly over the observations and the Monte Carlo signs.

\medskip
\noindent\textbf{Extension to bounded observations.}
Although the results are stated for Bernoulli observations, the
arguments above also establish Theorems~1, 2, and~4, and
Proposition~3, for i.i.d.\ observation vectors with coordinates
in $[0,1]$, defining $p_u=\mathbb{E}[X_i(u)]$.
Indeed, the pairwise differences still lie in $[-1,1]$, so the
empirical Bernstein inequality, the symmetrization argument,
the bounded-differences estimates, and the
Bartlett--Bousquet--Mendelson inequality apply without change.
For Proposition~3, the binary identity
$\sum_{i=1}^n X_i(u)^2=\sum_{i=1}^n X_i(u)$ is unnecessary:
the bound $\sum_{i=1}^n X_i(u)^2\le n$ suffices.
Consequently, all four results extend with unchanged constants.

\section{A proof for Theorem $5$}

Define
\(
Z(u)=\hat p_u-\frac12.
\)
Then
\(
\hat p_t-\hat p_s
=
\max_{u\in\mathcal X}Z(u)-Z(s).
\)
Since $\mathbb E(Z(s))=\epsilon$, we have
\[
\mathbb E(\hat p_t-\hat p_s)
=
\mathbb E\left(\max_{u\in\mathcal X}Z(u)\right)-\epsilon.
\]

For every $u\in\mathcal X$, the variable
$Z(u)-\mathbb E(Z(u))$ is subgaussian with variance proxy
$\sigma^2=1/(4n)$. Therefore, by the standard maximal inequality for
subgaussian random variables,
\[
\mathbb E\left(\max_{u\in\mathcal X}Z(u)\right)
\leq
\max_{u\in\mathcal X}\mathbb E(Z(u))
+
\sigma\sqrt{2\log A}
=
\epsilon+\sqrt{\frac{\log A}{2n}}.
\]
It follows that
\[
\mathbb E(\hat p_t-\hat p_s)
\leq
\sqrt{\frac{\log A}{2n}}.
\]

For the lower bound, define
\(
M=\max_{u\in\mathcal X\setminus\{s\}}Z(u).
\)
Since
\(
\hat p_t-\hat p_s
=
\bigl(M-Z(s)\bigr)_+,
\)
and $x_+\geq x$, we have
\[
\mathbb E(\hat p_t-\hat p_s)
\geq
\mathbb E(M)-\mathbb E(Z(s))
=
\mathbb E(M)-\epsilon.
\]
For every $u\neq s$, define
\[
Y(u)
=
2\sqrt n\,Z(u)
=
\frac1{\sqrt n}
\sum_{i=1}^n\bigl(2X_i(u)-1\bigr).
\]
Since $X_i(u)\sim\operatorname{Ber}(1/2)$ for $u\neq s$, the variables
$2X_i(u)-1$ are independent Rademacher variables. Moreover, the
collections $Y(u)$ are independent across $u$. Set $d=A-1$. By assumption,
\(
n\geq 7\) and 
\(2\leq d\leq \exp(n/3).
\)
Theorem~7 of \cite{orabona2015optimal}, applied to the corresponding
unnormalized random walks, gives an explicit lower bound on their
expected maximum. In particular, there exist universal constants
$d_0\geq2$ and $c_0'>0$ such that, whenever $d\geq d_0$,
\[
\mathbb E\left(
\max_{u\in\mathcal X\setminus\{s\}}Y(u)
\right)
\geq
c_0'\sqrt{\log d}.
\]
For completeness, the same conclusion holds uniformly for
$2\leq d<d_0$. Indeed, choose any two distinct indices
$u_1,u_2\neq s$ and define
\(
W=Y(u_1)-Y(u_2).
\)
Then
\(
\mathbb E(W^2)=2\)
and
\(\mathbb E(W^4)\leq12.
\)
Applying Paley--Zygmund's inequality to $W^2$ gives
\[
\mathbb P(|W|\geq1)
=
\mathbb P\left(W^2\geq\frac12\mathbb E(W^2)\right)
\geq
\frac{(\mathbb E(W^2))^2}
     {4\mathbb E(W^4)}
\geq
\frac1{12}.
\]
Consequently,
\[
\mathbb E\left(\max\{Y(u_1),Y(u_2)\}\right)
=
\frac12\mathbb E|W|
\geq
\frac1{24}.
\]
Since $d<d_0$, this is at least a universal constant multiple of
$\sqrt{\log d}$. Therefore, for every admissible $A$ and $n$,
\[
\mathbb E\left(
\max_{u\in\mathcal X\setminus\{s\}}Y(u)
\right)
\geq
c\sqrt{\log(A-1)}
\]
for a universal constant $c>0$. Recalling that $Y(u)=2\sqrt n\,Z(u)$, it follows that
\[
\mathbb E(M)
\geq
\frac c2\sqrt{\frac{\log(A-1)}{n}}.
\]
Choose $a=c/4$ in the definition
\[
\epsilon
=
a\sqrt{\frac{\log(A-1)}{n}}.
\]
Then
\[
\mathbb E(\hat p_t-\hat p_s)
\geq
\mathbb E(M)-\epsilon
\geq
\frac c4\sqrt{\frac{\log(A-1)}{n}}
\geq
c'\sqrt{\frac{\log A}{n}}
\]
for a universal constant $c'>0$. By choosing a sufficiently small  universal
constant $c_0$, we attain  $\epsilon\leq1/2$. 

It remains to obtain a probability lower bound. Define
\(
q=\hat p_t-\hat p_s.
\)
Since
\(
|M|
\leq
\max_{u\in\mathcal X\setminus\{s\}}|Z(u)|,
\)
the standard maximal inequality for squared subgaussian variables gives
\[
\mathbb E(M^2)
\leq
C\frac{\log A}{n}
\]
for a universal constant $C>0$. Moreover,
\[
\mathbb E(Z^2(s))
=
\operatorname{Var}(Z(s))+\epsilon^2
\leq
\frac1{4n}+\epsilon^2
\leq
C'\frac{\log A}{n}.
\]
Notice that 
\[
0\leq q
=
\bigl(M-Z(s)\bigr)_+
\leq
|M|+|Z(s)|.
\]
Therefore, we have
\(
q^2
\leq
2M^2+2Z(s)^2,
\)
and hence
\(
\mathbb E(q^2)
\leq
C''{\log (A)}/{n}
\)
for a universal constant $C''>0$. Applying Paley--Zygmund's inequality to the nonnegative variable $q$
with $\theta=1/2$ yields
\[
\mathbb P\left(
q\geq\frac12\mathbb E(q)
\right)
\geq
\frac{\mathbb E^2(q)}
     {4\mathbb E(q^2)}
\geq
\frac{(c')^2}{4C''}
\triangleq c_2.
\]
Next, observe that 
\[
\frac12\mathbb E(q)
\geq
\frac{c'}2\sqrt{\frac{\log A}{n}}.
\]
Setting $c_1=c'/2$ gives
\[
\mathbb P\left(
\hat p_t-\hat p_s
\geq
c_1\sqrt{\frac{\log A}{n}}
\right)
\geq c_2.
\]

Finally, for a confidence set of the form
\(
I(X^n)
=
\left\{
u:\hat p_u\geq\hat p_t-D(X^n)
\right\},
\)
we have
\(s\in I(X^n)\) is equivalent to 
\(
\hat p_t-\hat p_s\leq D(X^n).
\)
Therefore,
\[
\begin{aligned}
\mathbb P\left(
D(X^n)\geq
c_1\sqrt{\frac{\log A}{n}}
\right)
&\geq
\mathbb P\left(
\hat p_t-\hat p_s
\geq
c_1\sqrt{\frac{\log A}{n}}
\right)
-
\mathbb P\left(s\notin I(X^n)\right) \geq c_2-\delta.
\end{aligned}
\]
It follows that
\[
\mathbb E(D(X^n))
\geq
c_1(c_2-\delta)
\sqrt{\frac{\log A}{n}}.
\]
The deterministic statement follows immediately. Indeed, if
\(
r_{A,n}
<
c_1\sqrt{{\log (A)}/{n}}
\)
along an infinite subsequence, then along that subsequence
\[
\mathbb P\left(
\hat p_t-\hat p_s\leq r_{A,n}
\right)
\leq
1-c_2,
\]
contradicting the assumption that this probability converges to one.

\section{Sequential Rank-Based Confidence Sets}

We now present a confidence set construction based on
Holm sequential rank thresholds. Unlike naive post-selection multiple testing, the procedure avoids conditioning on the empirically selected winner and
instead directly controls the probability that the true largest mean variable falls below
a data-dependent empirical rank threshold. Let
\(
\hat p_{(1)} \ge \hat p_{(2)} \ge \cdots \ge \hat p_{(A)}
\) denote the empirical means sorted in decreasing order. Let
\(
u_{(1)},u_{(2)},\dots,u_{(A)}
\) be the corresponding indices, so that 
\(
\hat p_{(j)}=\hat p_{u_{(j)}}.
\) Empirical ties are resolved using the fixed tie-breaking rule
specified in the main text, so that $u_{(1)}=t$. Fix nonnegative error budgets
\(
\alpha_2,\dots,\alpha_A
\)
satisfying
\(
\sum_{k=2}^A \alpha_k \le \delta.
\) Define the thresholds
\[
c_k
:=
\sqrt{
\frac{
2\log((A-1)/\alpha_k)
}{
n
}
},
\qquad
k=2,\dots,A.
\]
We assume throughout that the thresholds are nonincreasing:
\(
c_2 \ge c_3 \ge \cdots \ge c_A.
\) A natural Holm-style allocation is 
\( \alpha_k
=
{
\delta
}/({
H_{A-1}(A-k+1)
}),
\) where
\(
H_{A-1}=\sum_{m=1}^{A-1}(1/m)
\) is the \((A-1)\)-st harmonic number. Since
\(
\sum_{k=2}^A \alpha_k = \delta,
\) this choice satisfies the required budget constraint. Define
\[
\hat k
=
\max
\left\{
k\in\{1,\dots,A\}:
\hat p_{(1)}-\hat p_{(j)}
\le c_j
\text{ for all } j=2,\dots,k
\right\}.
\]
In words, starting from the empirical winner, we sequentially retain lower-ranked variables until the empirical gap exceeds the corresponding threshold. The resulting confidence set is
\(\mathcal{I}^{\mathrm{Holm}}=
\{
u_{(1)},\dots,u_{(\hat k)}
\}.\)
\begin{lemma}
\label{thm:sequential-holm}
Assume
\(
c_2 \ge c_3 \ge \cdots \ge c_A.
\) Then
\[
\mathbb{P}(s\in \mathcal{I}^{\mathrm{Holm}})\ge 1-\delta.
\]

\end{lemma}

\begin{proof}
Let
\(
r\in\{1,\dots,A\}
\) denote the empirical rank of the largest mean variable \(s\), meaning \(
s=u_{(r)}.
\) Suppose
\(
s\notin \mathcal{I}^{\mathrm{Holm}}.
\) Then necessarily
\(
r>\hat k.
\) By the definition of \(\hat k\), this implies that there exists some
\(
j\in\{2,\dots,r\}
\) such that
\(
\hat p_{(1)}-\hat p_{(j)} > c_j.
\) Since the empirical means are sorted in decreasing order,
\(
\hat p_{(1)}-\hat p_{(r)}
\ge
\hat p_{(1)}-\hat p_{(j)}.
\)
Further, since the thresholds are non-increasing,
\(
c_r \le c_j.
\)
Therefore,
\(
\hat p_{(1)}-\hat p_{(r)} > c_r.
\) Recalling that
\(
\hat p_{(r)}=\hat p_s,
\)
we obtain
\[
\{s\notin \mathcal{I}^{\mathrm{Holm}}\}
\subseteq
\bigcup_{r=2}^A
\{
\hat p_{(1)}-\hat p_s > c_r
\}.
\]
Now observe that
\[
\hat p_{(1)}-\hat p_s
=
\max\left\{0,\max_{u\ne s}(\hat p_u-\hat p_s)\right\}.
\]
Hence
\[
\mathbb{P}(s\notin \mathcal{I}^{\mathrm{Holm}})
\le
\sum_{r=2}^A
\mathbb{P}\left(
\max_{u\ne s}
(\hat p_u-\hat p_s)
> c_r
\right).
\]
Fix any \(u\ne s\), and define
\(
Z_i(u)
=
X_i(u)-X_i(s).
\)
Then
\(
Z_i^{(u)}\in[-1,1],
\) and since \(s\) is the largest mean variable,
\(
\mathbb E(Z_i^{(u)})
=
p_u-p_s
\le 0.
\)
By Hoeffding's inequality,
\[
\mathbb{P}(
\hat p_u-\hat p_s > c
)
\le
\exp\left(
-\frac{nc^2}{2}
\right).
\]
Applying the union bound over all \(u\ne s\),
\[
\mathbb{P}\left(
\max_{u\ne s}
(\hat p_u-\hat p_s)
> c_r
\right)
\le
(A-1)
\exp\left(
-\frac{
nc_r^2
}{
2
}
\right).
\]
By the definition of \(c_r\),
\[
(A-1)
\exp\left(
-\frac{
nc_r^2
}{
2
}
\right)
=
\alpha_r.
\]
Therefore,
\[
\mathbb{P}(s\notin \mathcal{I}^{\mathrm{Holm}})
\le
\sum_{r=2}^A \alpha_r
\le
\delta.
\]
Hence
\(
\mathbb{P}(s\in \mathcal{I}^{\mathrm{Holm}})\ge 1-\delta.
\)
\end{proof}
The key feature of Lemma~\ref{thm:sequential-holm} is that it avoids the
invalidity of naive post-selection multiple testing. Rather than conditioning
on the empirically selected winner and subsequently testing pairwise hypotheses,
the procedure directly controls the probability that the largest mean variable falls
below a sequential empirical rank threshold. The resulting confidence set remains fully finite-sample 
while adaptively allocating error budgets across empirical ranks through the sequence \(\alpha_2,\dots,\alpha_A\). The Holm-style allocation gives nonincreasing thresholds
across empirical ranks while satisfying the prescribed
error-budget constraint.

\bibliographystyle{siamplain}
\bibliography{references}